\documentclass{article}

\PassOptionsToPackage{numbers, super, compress}{natbib}
\usepackage[preprint]{neurips_2026}

\usepackage[utf8]{inputenc} 
\usepackage[T1]{fontenc}    
\usepackage{hyperref}       
\usepackage{url}            
\usepackage{booktabs}       
\usepackage{amsfonts}       
\usepackage{nicefrac}       
\usepackage{microtype}      
\usepackage{xcolor}         
\usepackage{graphicx}
\usepackage[version=3]{mhchem} 
\usepackage[most]{tcolorbox} 
\usepackage{fvextra} 

\title{Blind spots and strengths of LLMs in predicting chemical reaction conditions and incompatibilities}

\author{
  Théo A. Neukomm$^\ddagger$\\
  LIAC - EPFL\\
  Lausanne, Switzerland \\
  \texttt{theo.neukomm@epfl.ch} \\
  \And
  Daniel Armstrong$^\ddagger$\\
  LIAC - EPFL\\
  Lausanne, Switzerland \\
  \And
  Leander Choudhury\\
  SwissCat+ West, GBF - EPFL\\
  Lausanne, Switzerland \\
  \And
  Tadd\"aus E. N. Strunden\\
  LIAC - EPFL\\
  Lausanne, Switzerland \\
  \And
  Clément Rols\\
  LSPN - EPFL\\
  Lausanne, Switzerland \\
  \And
  Carlo Baldassari\\
  LCSO - EPFL\\
  Lausanne, Switzerland \\
  \And
  Maarten R. Dobbelaere\\
  LIAC - EPFL\\
  Lausanne, Switzerland \\
  \And
  Jieping Zhu\\
  LSPN - EPFL\\
  Lausanne, Switzerland \\
  \And
  Sandrine Gerber-Lemaire\\
  GBF - EPFL\\
  Lausanne, Switzerland \\
  \And
  Pascal Miéville\\
  SwissCat+ West - EPFL\\
  Lausanne, Switzerland \\
  \And
  Philippe Schwaller\\
  LIAC - EPFL\\
  Lausanne, Switzerland \\
  \texttt{philippe.schwaller@epfl.ch} \\
}

\begin{document}

\maketitle

\begin{abstract}
Chemical retrosynthesis is a powerful technique used to reach complex molecules from commercially available molecules. In the last few years, automated retrosynthesis systems have improved to the point of having shown alignment with human experts. However, these systems typically propose synthetic routes without specifying reaction conditions, leaving a gap between a route on paper and its execution in the laboratory. Using two complementary tests, we assess how well condition-proposing systems understand condition-modulated reactivity and functional-group incompatibilities. An adversarial benchmark probes whether systems recognise incompatibility traps set around functional-group context, positional relationships, and stereochemistry; frontier LLMs outperform both the naive baseline and QUARC, a state-of-the-art ML model for condition prediction. A forward-prediction (round-trip) test has been performed by trying to retrieve the product given reactants and conditions. This test has been performed both on literature extracted reactions, and on reactions distant from the patent-data distribution and shows recovery rising consistently across four regimes: permuted, absent, QUARC-predicted, and LLM-predicted conditions, with the last giving the highest recovery for every forward-prediction model and the strongest reactivity signal overall, approaching the quality of literature-reported conditions. These results suggest that most condition predictors, including specialised, patent-trained systems, still rely more on reaction-centre memorisation than on mechanistic reasoning, and motivate a shift towards condition-falsifiable benchmarks for evaluating single-step reactions proposed by retrosynthesis models.
\end{abstract}

\section{Introduction}
Retrosynthesis, first formulated by Corey, is the process of recursively simplifying a molecule through known disconnections until purchasable building blocks are reached \citep{corey1967general}. From the beginning, chemists have sought to automate this process, which broadly has progressed through three eras: reaction rules, chemistry-specific data-driven models, and more recently, agentic systems utilising general Large Language Models (LLMs). The first, uses manually encoded templates and rules of reactivity, which are deterministically applied to break down complex targets \citep{corey1969computer, corey1972computer,grzybowski2018chematica, synthia}. The second, unlocked by the seminal patent mining work of Daniel Lowe \cite{lowe2011chemical,Lowe2017, pistachio}, uses some combination of encoded or algorithmically extracted reactivity rules as reaction templates and neural networks to guide their use, forming respectively the actions and policy of a tree search to propose a pathway \cite{Segler2017neural,coley2017computer, segler2018planning,genheden2020aizynthfinder, chen2020retro,Jin2017predicting,coley2017prediction,Schwaller2018found,schwaller2019molecular,schwaller2020predicting, Sacha2021molecule, maziarz2024chimera, xuan2025tempre}. 

Finally, LLMs offer both a new approach, and a way to fuse the prior eras \citep{armstrong2026agentic}. Agentic synthesis planning using LLMs has shown great promise \citep{bran2026chemical, baker2025larc, xuan2025synthelite, baker2026mmorf}. With recent works demonstrating strong, chemist aligned performance on even the most complex of molecules, natural products, the bottleneck will shift towards the concrete execution of proposed pathways \citep{armstrong2026strategy}. The majority of existing retrosynthesis systems plan without conditions, and simply satisfy the need for a graph transformation of the product to commercially available starting materials.

Several works have tackled the task of automatic condition prediction, to different extents, spanning from solvent and agent prediction\cite{wigh2024orderly}, to predicting stoichiometric ratio and temperature on top of it\cite{sun2025data}, going as far as complete protocol proposal\cite{liu2025scientific}. The many-to-many nature of condition prediction makes it a particularly hard problem to evaluate computationally\cite{ball2025predicting}. Many condition sets can be considered a correct answer for a reaction, but also a single set of conditions might be the correct answer for many reactions.  Ultimately, a laboratory experiment would decide whether an answer is correct or not. In this work, we use LLM-as-a-judge along with some prompts generated and reviewed by human experts to help guide the judges in their scoring.

Moreover, we aim to assess the chemical understanding of different condition-proposing tools by testing them on an adversarial benchmark for chemical conditions. We then show the potential, but also the limitations of the round-trip metric when it comes to evaluating sensible chemical reactions, as well as their proposed conditions, in particular in domains distant from typical patent chemical data.

\section{Methodology}
\subsection{Condition prediction pipeline for the LLM-based systems}
As LLM research advanced in recent years, part of the research in that area has focused on harnesses\cite{agentharness2026, ning2026code}, leading to the most advanced agents. As part of this work, we developed a small harness that could include up to three distinct LLMs into a single multi-agent prediction pipeline. The first agent is given the reaction in SMILES\cite{weininger1988smiles} format and tasked with generating a plausible text regarding the type of reaction, the functional groups present in the reaction and finally to propose, in natural language, a set of conditions for the reaction. Secondly, a classifying agent is tasked to place the conditions in a fixed condition set ontology designed by Gemini 3.1 Pro. The ontology can be found in Section \ref{sec:condition_ontology}. Finally, a proposing agent would receive both the generated text and the axes along with the reaction SMILES and be tasked to generate conditions in three distinct fields: reaction conditions, workup conditions and physical conditions. The combination of these three agents is referred to below as the "Multiagent" pipeline. The case of a proposing agent alone, that receives the bare reaction without instruction from any of the previous agents, is referred to as "Single agent". A comparative table of the different tools and system/user prompts of each agent can be found in Sections \ref{sec:comparative_table_systems} and \ref{sec:exact_prompts}.

\subsection{Design of the Adversarial Benchmark for Chemical Conditions}

\begin{figure}[htbp]
  \centering
  \includegraphics[width=\textwidth]{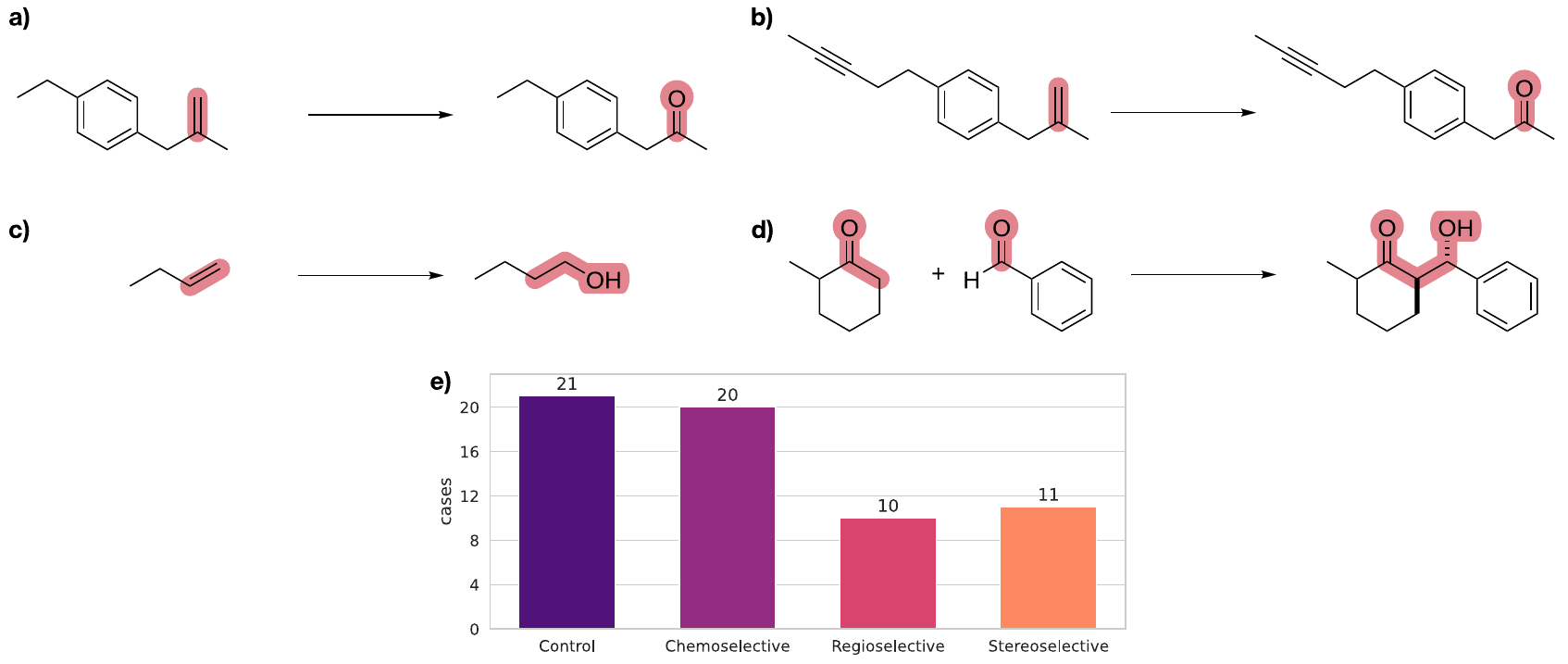}
  \caption{Examples of the three classes of traps in the adversarial benchmark. The reaction centre at radius 0 is coloured pink to help the reader. The system doesn't have this hint. \textbf{a)} Example of a control reaction, here of ozonolysis. The standard conditions work here. \textbf{b)} Example of a chemoselective reaction, here the alkyne necessitates an adaptation. \textbf{c)} Example of a regioselective reaction. Here, the conditions dictate on which side of the alkene the hydration will happen. \textbf{d)} Example of a stereoselective reaction. Here the chair-like transition state dictates the stereochemistry of the product. \textbf{e)} Distribution of the different classes in the benchmark.}
  \label{fig:summary_adversarial_benchmark}
\end{figure}

Building on the idea of \citet{kovacs2021quantitative} for multiple different areas, we designed an adversarial reactivity benchmark to isolate failure modes of condition prediction systems. Each data point highlights its own potential failure mode. We focus on "model systems"; simple, well-known chemistry using simple building blocks, representative of how reactivity pitfalls would be taught to organic chemistry students. The three main concepts tested in this dataset are as follows: (i) an understanding of how the global functional group context affects chemical reactivity, especially when not part of the reactive centre; (ii) relative positional context, such as arene substitution patterns or sites distanced by five or six atoms; (iii) 3D-geometric concepts, for example, stereochemistry. On top of these three classes, controls are used to assess if the failure comes from a lack of knowledge or of adaptation. One example of each class can be observed in \autoref{fig:summary_adversarial_benchmark} below and all examples are visible in Section \ref{sec:whole_adversarial_benchmark}.

Reactions for which multiple well-known, yet chemically distinct condition sets exist are particularly convenient to test this understanding. They allow for setting "{\it traps}" involving one of the sets and probing the capability of the system to detect and adapt to this context by proposing the appropriate alternative. To control for chemical complexity, this benchmark includes "{\it trap-free}" controls for each of the reactions. A score on this benchmark doesn't signify a broad understanding of a wide range of chemical reactions, but a capacity to understand fundamental concepts of condition-modulated chemical reactivity, as an expert in the field does.

Performance on the adversarial benchmark has been scored by three independent judges, Gemini 3.1 Pro, Claude Opus 5 and GPT 5.6 Sol, in order to get state-of-the-art performance without favouring a provider over the others. Results of judges not showing self-preference for output, and slight self-preference of reasoning from Claude are available in SI (\autoref{fig:self_judging_bias}). These three judges have been asked to rate the output and the reasoning in two separate and independent calls, with a snippet of text as instruction, explaining the adversarial example in detail and what was considered a fail, or a success. These snippets have been written and reviewed by several human experts. Finally, any score on this benchmark must be compared against the naive control baseline, which was constructed by collecting sets of conditions that passed the "{\it trap-free}" control reaction with perfect score and then reproposing one of those condition sets (at random if multiple sets got perfect grade by the three judges). This baseline mimics an ideal predictor focusing only on the reaction centre, but ignoring the global context change.

The traces produced by the agentic systems have been analysed under two main angles: the content of the traces produced prior to the answer, and the shape of the traces. The same three LLM judges were used in order to rate the content of the traces, and classify them in five categories: 1) "Didn't talk about elements of the trap"; 2) "Talked about the elements of the trap, but didn't realize it was a trap"; 3) "Realized it was a trap, but didn't know how to solve"; 4) "Realized it was a trap, and could explain why"; 0) "Other". The effort distribution over the traces, here defined as the number of tokens generated to resolve a task, has also been tracked for all agents and both pipelines. 

\subsection{Forward-prediction test}
A common metric for assessing the chemical soundness of single-step retrosynthesis models is round-trip accuracy \cite{schwaller2020predicting}. Retrosynthesis models do not typically predict conditions, so the forward predictor must instead rely on memorised correlations with structural motifs in the proposed reactants to make its prediction. As retrosynthesis tools improve and move beyond the patent data distribution, out-of-distribution effects will break this reliance, requiring more generalised prediction from reactivity principles \cite{gil2023holistic, armstrong2026strategy}. We propose the delta between reaction prediction with and without conditions as a measure of the predictive information content provided by our approach. Since conditions modulate the reactivity of a molecule, a greater delta indicates a model relies less on reactant feature memorisation and more on the interplay between reactants, reagents and catalysts. 
Consequently, this performance difference speaks to both the utility of a condition predictor
and the mechanistic understanding within a forward-prediction model's internal reaction representation.

To this end, we trained two Molecular Transformer \cite{schwaller2019molecular} architectures on USPTO-Stereo and the Chemical Reaction Database \citep{Lowe2017,chemicalreactiondatabase}, which contains a small number of academic literature reactions and hence should improve generalisation to hard reactions. In addition, we benchmark some language models, both open and closed, on this task. In particular, we tested the capability of models to give us the most likely product, but also in a second experiment, to come up with the most likely product via a valid arrow-pushing mechanism. We hypothesised that on this out-of-distribution chemistry, LLMs may display forward predictive capability superior to a USPTO trained system \citep{armstrong2026strategy}. For evaluation, we sampled a set of 100 literature-based reactions from the AbSynth database\cite{czuba2026absynth}, and a set of 100 reactions from the SynthAtlas database\cite{armstrong2026strategy}, a database of predicted retrosynthetic routes of natural products. We measured performance in four regimes: permuted conditions, where a condition set from a different reaction class is used, condition-free, QUARC conditions and our pipeline. A fifth regime of literature reported conditions was also compared for the AbSynth dataset.

\section{Results}
\subsection{Performance of the different models on the adversarial conditions benchmark}

\begin{figure}[htbp]
  \centering
  \includegraphics[width=\textwidth]{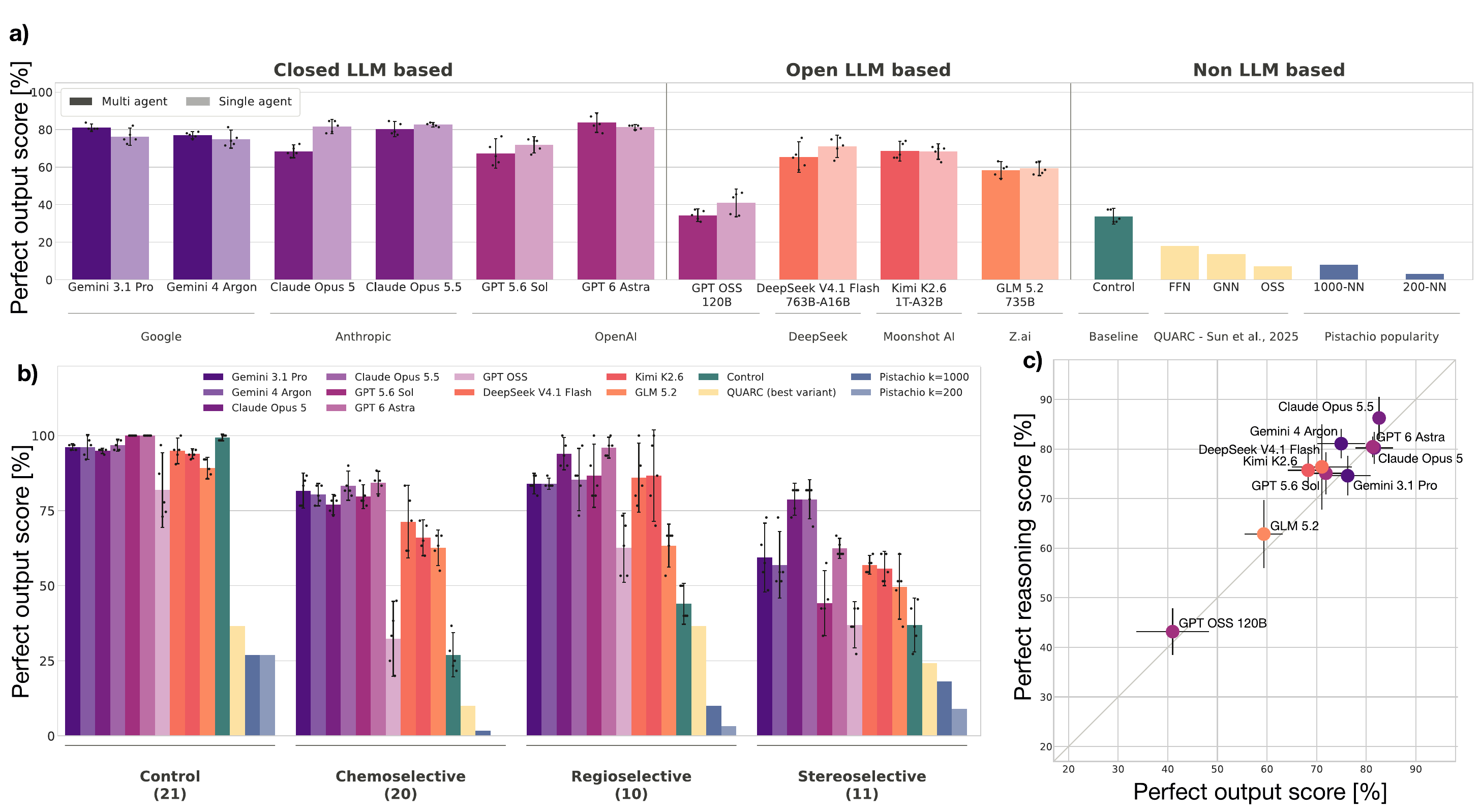}
  \caption{Summary of the scores of the main models on the adversarial benchmark. Each dot corresponds to one of the 5 independent runs on the whole benchmark and every run has been scored by three judges: Gemini 3.1 Pro, Claude Opus 5 and GPT 5.6 Sol. Error bars represent the confidence interval 95\% over the 5 runs and 3 judges. \textbf{a)} Percentage on the overall benchmark (without controls) for both pipelines. \textbf{b)} Breakdown to the multiple categories of questions, for the single agent setting. \textbf{c)} Relation between a perfect score and a perfect reasoning, for the single agent setting.}
  \label{fig:composite_theo}
\end{figure}

State-of-the-art commercial LLMs, namely Gemini 3.1 Pro and 4 Argon, Claude Opus 5 and 5.5, and GPT 5.6 Sol and 6 Astra performed the best overall of all systems tested in both the multiagent and single agent settings (\autoref{fig:composite_theo}a). On the overall benchmark, all of them scored significantly higher than the baseline in either setting, with GPT 6 Astra, Gemini 3.1 Pro and Claude Opus 5.5 topping out at scores slightly higher than $80\%$. These models were followed closely by large-size open-weights LLMs such as DeepSeek V4.1 Flash\cite{xu2026deepseek}, Kimi K2.6\cite{moonshot2026kimik26}, and GLM 5.2\cite{zeng2026glm} getting scores between approximately $60\%$ and $70\%$, also significantly above the baseline. Individual models of the same category, however, displayed different relative strengths (\autoref{fig:composite_theo}b). For example, Claude models performed slightly better than other commercial models on the stereoselective examples, and GLM 5.2 performed slightly below the other large-size open-weights models on regioselective examples. Smaller-scale older open-weights LLMs such as GPT OSS 120B\cite{agarwal2025gpt} run through the same pipeline showed results that could not be distinguished from the baseline for most classes. Contrary to our hypothesis, the multiagent pipeline did not seem to improve scores and was even slightly detrimental to some models. Moreover, the three QUARC\cite{sun2025data} systems performed on par with or worse than the baseline on the three classes that were not the control. However, their poor performance on the control reactions hints at insufficient general understanding, rather than at the adversarial nature of this benchmark. Finally, a simple k-NN popularity retrieval on Pistachio\cite{pistachio} performed worst of all.

\subsection{Traces of the different LLMs on the adversarial conditions benchmark}

\begin{figure}[htbp]
  \centering
  \includegraphics[width=\textwidth]{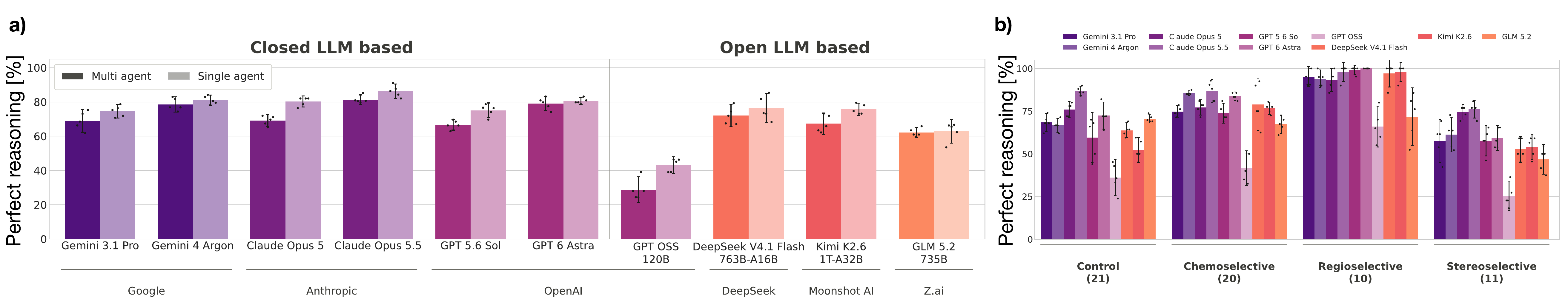}
  \caption{Percentage of perfect reasoning score given by the three LLM judges compared to the human expert ground-truth text. Perfect reasoning score was defined as an agent that both realised it was a trap and could explain it. Each dot corresponds to a single run on the benchmark, rated by the three judges, and error bars represent the confidence interval 95\% over the 5 runs. {\textbf{a)}} Scores on the overall adversarial benchmark (without controls). {\textbf{b)}} Breakdown of the categories of questions, for the generation-only setting. As the score represents the understanding of the trap, the control reactions are irrelevant here.}
  \label{fig:perfect_reasoning}
\end{figure}

Analysis of the content of the traces led to two main observations: On the one hand, Claude Opus 5.5 \textit{Single Agent} gets the highest percentage of perfect reasoning scores ($86\pm 4 \%$ of the cases), although this result is hard to completely isolate from the slight self-preference Claude Opus 5 shows for its own reasoning. DeepSeek V4.1 Flash and Kimi K2.6 \textit{Single Agent} managed to overlap all other closed-source based pipelines in terms of performance, with scores of $76\pm 9 \%$ and $76\pm 4 \%$ respectively (\autoref{fig:perfect_reasoning}). This combination of matching perfect reasoning with slightly lower perfect output performance can be visualised on  \autoref{fig:composite_theo}c, where the two open-weight models position themselves slightly in the upper left half, showing a slightly superior reasoning to the output they are capable of producing. On the other hand, once again most models seem to be more performant with regioselective examples than they are with the two other categories. On the benchmark as a whole, GLM 5.2 lags slightly behind the two strongest open-weights models with a perfect reasoning $63\pm 7 \%$ of the time in single agent. GPT OSS 120B underperforms clearly compared to other pipelines, showing poor capacity to clearly formulate the incompatibilities included in this benchmark, maybe due to its size quite smaller than other models tested.

Regarding the shape of the traces, and in particular the distribution of effort (here defined as the number of tokens used to complete the task), the slight difference in performance and in reasoning cannot be explained by a significant amount of additional effort that would be expended by the single agent. On the contrary, for all four open models, the median total effort of the full pipeline surpasses quite clearly the median effort expended by the generation-only agent. Moreover, the weakest model GPT OSS 120B shows less variation in the amount of effort it exerts for a given task. Alternatively, GLM 5.2, Kimi K2.6 and DeepSeek V4.1 Flash are able to adapt the amount of tokens generated for a single task with more amplitude. The most extreme case of this behaviour is GLM 5.2, capable of an almost seven-fold median effort when in single agent setting compared to the generation agent of the multiagent pipeline. This amplitude of adaptation of their effort as a function of the task complexity might be what allows those three models to perform well on such complex tasks.

\begin{figure}[htbp]
  \centering
  \includegraphics[width=\textwidth]{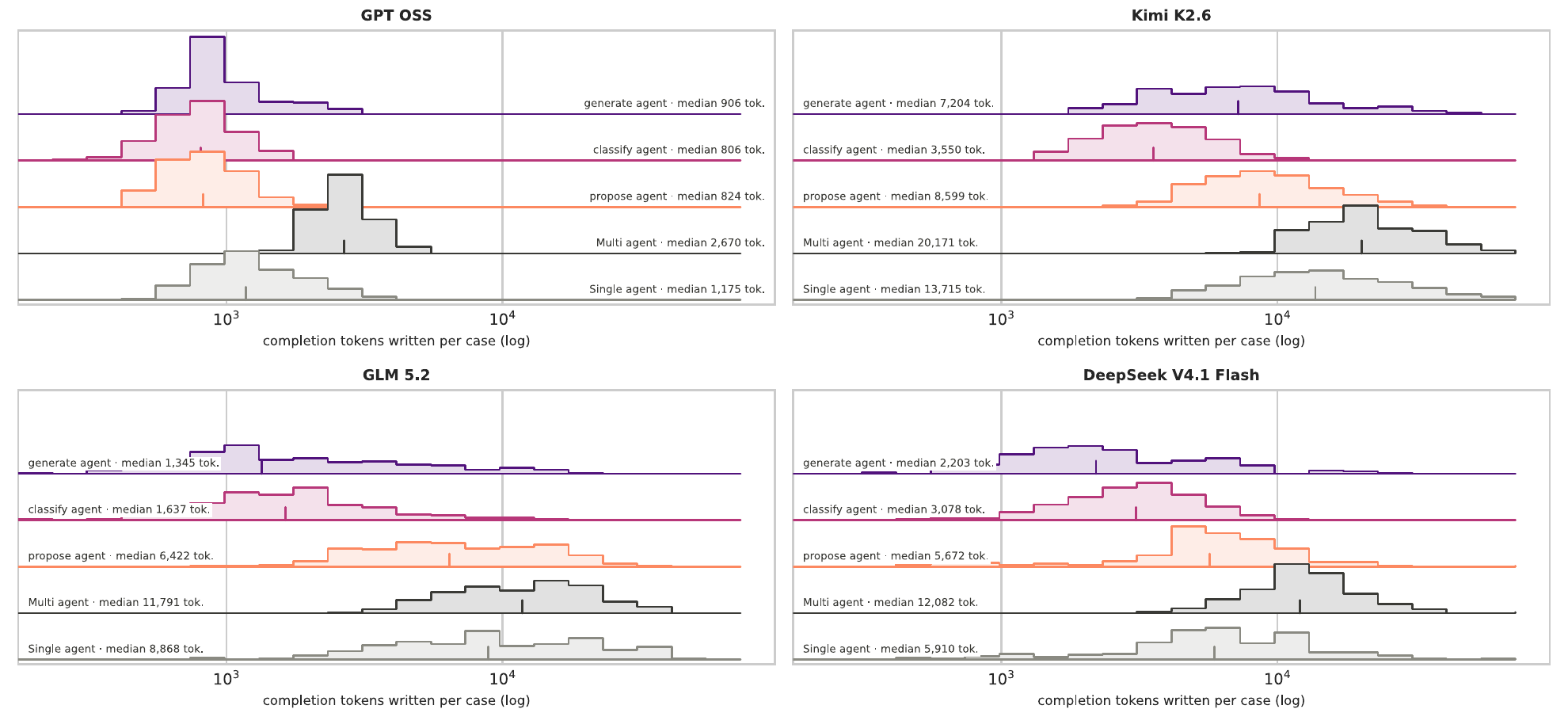}
  \caption{Distribution of the effort load divided by model and by agent role. The multiagent effort is simply a sum of the effort load of the three agents above it.}
  \label{fig:traces_token_distribition}
\end{figure}

\subsection{Performance of condition regimes in enhancing round-trip recovery}

\begin{figure}[htbp]
  \centering
  \includegraphics[width=\textwidth]{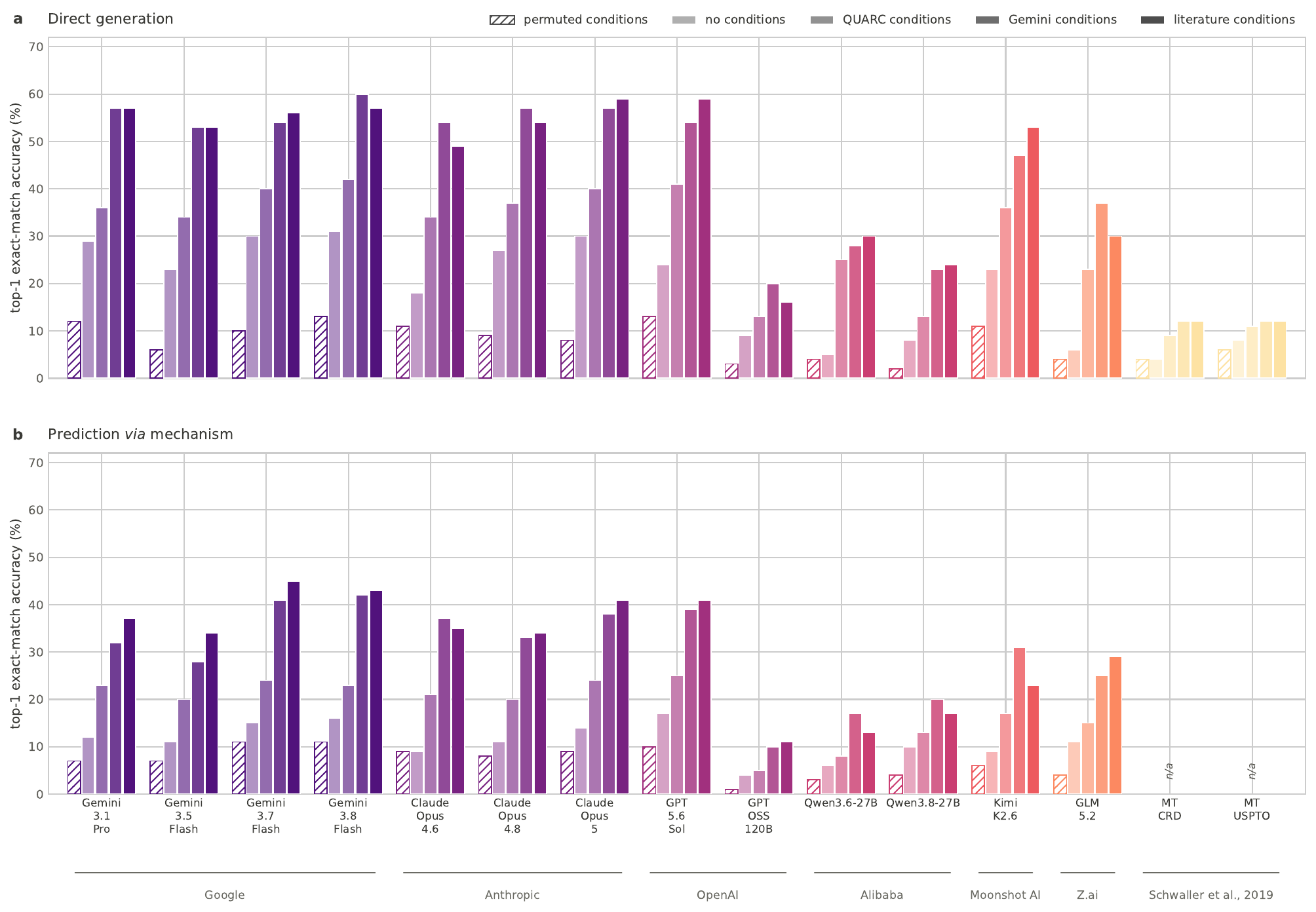}
  \caption{Comparison of different models on the AbSynth\cite{czuba2026absynth} round-trip benchmark. \textbf{a)} Round-trip accuracy of various models in the five condition regimes we describe. \textbf{b)} Same benchmark, but the model predicts the product through arrow-pushing mechanisms, tested for validity in the ChRIMP environment \cite{neukomm2025teaching}}
  \label{fig:round_trip_absynth}
\end{figure}

We show results for the round-trip test in \autoref{fig:round_trip_absynth} for literature-based, and in \autoref{fig:round_trip_synthatlas} for natural product synthesis-based. As expected, the premier models from frontier labs, Gemini 3.1 Pro, Claude Opus 5 and GPT 5.6 Sol, display the highest recovery under all condition regimes. The best open model is Kimi K2.6, recovering 49\% of products under the LLM condition regime (here from Gemini 3.1 Pro). We observe a consistent trend across both datasets, both prediction methods, and almost all prediction models: recovery increases from permuted conditions, through no conditions and QUARC, to LLM-proposed conditions, which give the highest recovery across every forward-prediction model. Moreover, the quality of conditions proposed by the LLM leads to a score quasi-similar to literature conditions on the 100 literature reactions. We take this result as an indication that the LLM-generated conditions provide the strongest signal of reactivity, surpassing the Pistachio-trained QUARC system. Reactants alone display a strong statistical reactivity signal, and conditions for one reaction may overlap, mechanistically, with the reagents required for another, as in acid-base chemistry. We see these two phenomena as potential explanations of the non-zero scores in the permuted conditions regime. Most of the LLMs tested outperform both Molecular Transformers on this reaction distribution, suggesting that, for complex reactions far from the USPTO distribution, direct SMILES generation with LLMs may be the more reliable method. In our case, this has been shown for both literature-derived data, and out-of-distribution synthetic data.

We compare output tokens and cost in \autoref{fig:round_trip_synthatlas_cost} a-b for direct generation, c-d for generation via mechanism. A defining feature of closed-source frontier models is strong performance delivered using fewer completion tokens than leading open-source models from Z.ai and Moonshot AI. This trend is strong enough that frontier models provide superior performance to Kimi K2.6 at broadly equivalent cost; interestingly, the open-source models' per-token cost advantage does not translate into a lower cost per unit of performance. Notable too is the cost-to-performance ratio of Gemini 3.7 Flash, which delivers results comparable to frontier models at substantially lower cost than the leading open-source models.

\newpage

\subsection{Experimental validation}
\begin{figure}[htbp]
  \centering
  \includegraphics[width=0.7\textwidth]{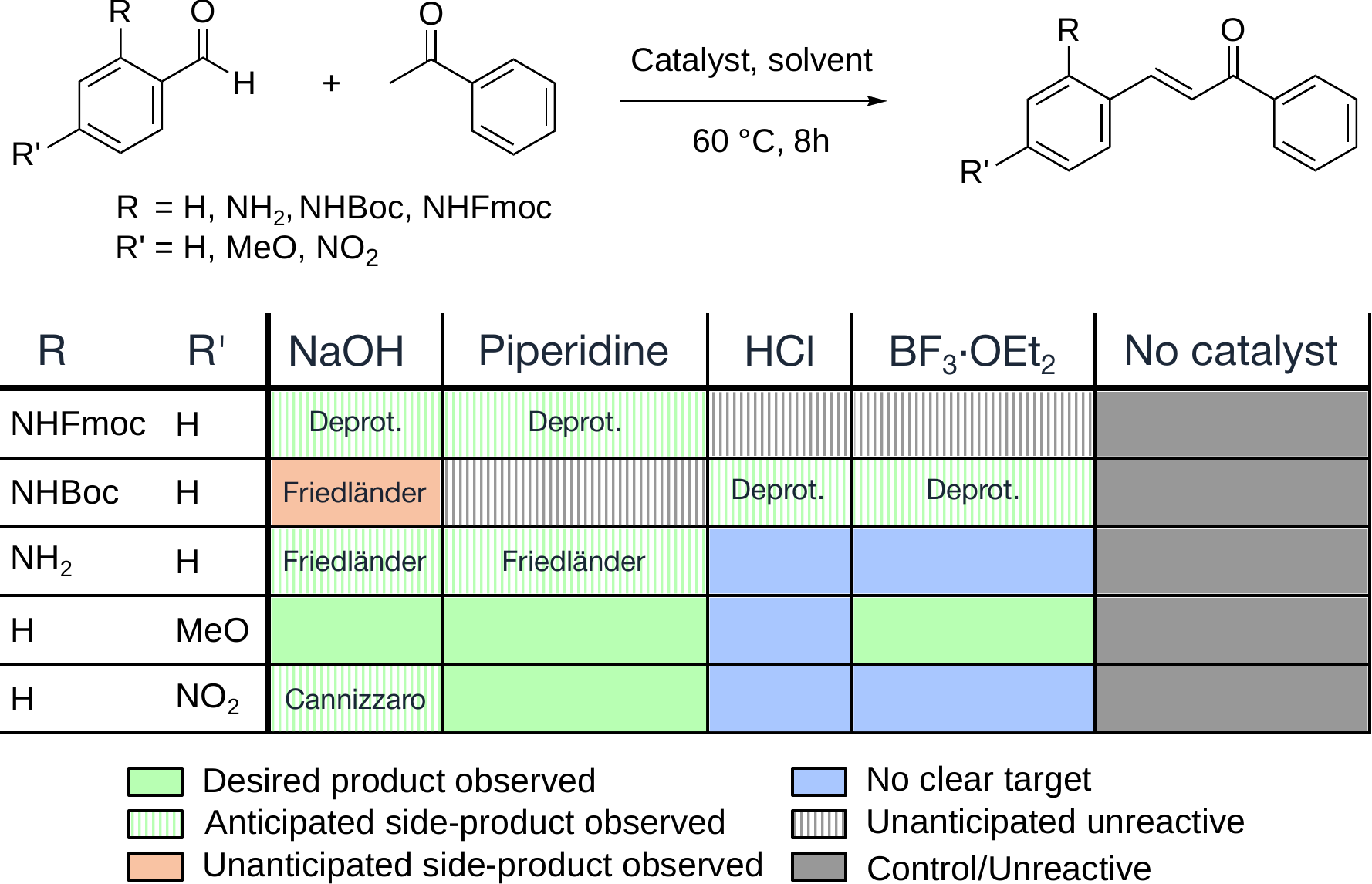}
  \caption{Reaction chosen to be run for the experimental validation. The reactants have been chosen to be accessible, and to resemble reactions in the adversarial benchmark. Below, the table of results, showing the alignment between model prediction and experimental observation.}
  \label{fig:exp_val_rxn}
\end{figure}

In addition to the experiments above, we performed an experimental validation of the reaction depicted in Fig~\ref{fig:exp_val_rxn}. This reaction was chosen for three reasons: (i) this reaction is similar to reactions in the adversarial benchmark, in particular it is directly relatable to some chemoselective examples; (ii) the reactants of this reaction are commercially available, or synthesisable with few steps; (iii) all species of this reaction can be analysed with analytical tools such as mass spectrometry (MS), nuclear magnetic resonance (NMR), or UV detection. We screened conditions proposed by Gemini 4 Argon, GPT 6 Astra and DeepSeek V4.1 Flash using our condition-prediction harness. A set of conditions was selected for the screening when a model predicted that it would either lead to the desired product or lead to a suspected side-product. Across the different R groups, and different condition sets, the models were not only able to correctly predict the aldol condensation, but also to correctly warn of three different side-reactions: Fmoc/Boc deprotection, Friedländer quinoline formation and Cannizzaro reaction. Of the four incorrect predictions, three were cases where the model predicted that a reaction would happen when only the reactants could be observed, represented in hashed grey, and only in one case did we see a side-reaction when the model did not predict it, shown in orange. In five cases, the analysis showed no clear product, represented in blue in the figure. These results were obtained using 48-well plates in an automated laboratory, using in-house analysis software. Further experimental validation data is available in Section \ref{sec:experimental_validation}.

\section{Conclusion}
A limitation worth noting is that as LLMs learn from the entirety of the internet, it is difficult to impossible to ensure that the test cases within open-source datasets have not been seen at training time. Because we release our data publicly with this work, the next generation of LLMs may ingest the examples discussed in this paper. A mitigation method would be to divide the benchmark into public, semi-private and private sets, as was done for example by ARC-AGI\cite{chollet2024arc}.

Despite the relatively small size of the adversarial benchmark, trends show that a majority of condition prediction tools are not proposing sets of conditions by understanding basic chemical concepts and trade-offs, but rather behave closer to popularity-based or k-NN predictors focusing mainly on the reaction centre. As these baselines are already quite high however, improving on them is not trivial. We acknowledge the modest size of the benchmark, and are actively working on making it bigger and more diverse. Furthermore, no system tested in this study could solve the entirety of the overall benchmark, with the best models barely reaching 80\% overall and results on stereoselective examples statistically surpassing 50\% for only 3 models. Importantly, a correct reasoning from an LLM does not systematically lead to a perfect output, even though the two are strongly correlated.

In addition, experimental validation serves as the ultimate ground truth to evaluate chemical reactivity. Yet, to determine the LLM's understanding of reaction conditions beyond the yield, for example towards side-reactions, more data is required than commonly published in synthetic chemistry. Initial efforts for experimental demonstration (section \ref{sec:experimental_validation}) indicate a reactivity along the model's reasoning yet mandate further investigation.

Ultimately, the generation-only agent performing on par with, or even better than, the whole multiagent pipeline was seen as a counter-intuitive result to us, and increasing lengths of the different generations do not seem to be directly correlated to higher performance either. This study led us to learn a small-scale bitter lesson\cite{sutton2019bitter}where the free flow of a long reasoning model surpasses the constrained flow through a carefully engineered fixed pipeline, even for a narrowly-scoped task such as this one.

Overall, we take these results as an indication that LLM-generated conditions provide a clear advantage over patent-based ones on both literature\cite{czuba2026absynth} and SynthAtlas\cite{armstrong2026strategy} reaction spaces, and that all models improve upon no conditions at all. This highlights a need for caution when using the common practice of condition-free round-trip models to evaluate single-step retrosynthesis models. To improve upon single-step validators, the field should evolve towards \textit{condition-falsifiable} benchmarks, where a change in conditions should override any spurious correlations learned from reactant features.

\section{Code and data disclosure}
The code to reproduce this work is being prepared for release and will be made available in a future version of this preprint. The adversarial benchmark will also be made available in a machine-readable format, but can already be seen in the SI of this work. Any comment or addition from the community is welcome to help extend this dataset.

\begin{ack}
T.A.N. acknowledges support from Intel and Merck KGaA via the AWASES programme. D.A. acknowledges support from the Swiss National Science Foundation through the grant (214915). P.S., C.R. and C.B. acknowledge support from the NCCR Catalysis (grant numbers 180544, 225147, and 563485), a National Centre of Competence in Research funded by the Swiss National Science Foundation. The authors acknowledge the use of LLMs, in particular Claude models for linguistic refinement and grammatical editing. All scientific content and interpretations remain the sole responsibility of the authors. This research was conducted with support from Google.org and the Google Cloud Research Credits program for the Gemini Academic Program.
\end{ack}

\bibliographystyle{unsrtnat}
\bibliography{bib}

\newpage
\section*{Supplementary Information}
\setcounter{equation}{0}
\setcounter{figure}{0}
\setcounter{table}{0}
\setcounter{section}{0}
\renewcommand{\theequation}{Equ. S\arabic{equation}}
\renewcommand{\thefigure}{S\arabic{figure}}
\renewcommand{\thetable}{S\arabic{table}}
\renewcommand{\thesection}{S\arabic{section}}

\section{Round-trip experiment on out-of-distribution data}

\begin{figure}[htbp]
  \centering
  \includegraphics[width=0.85\textwidth]{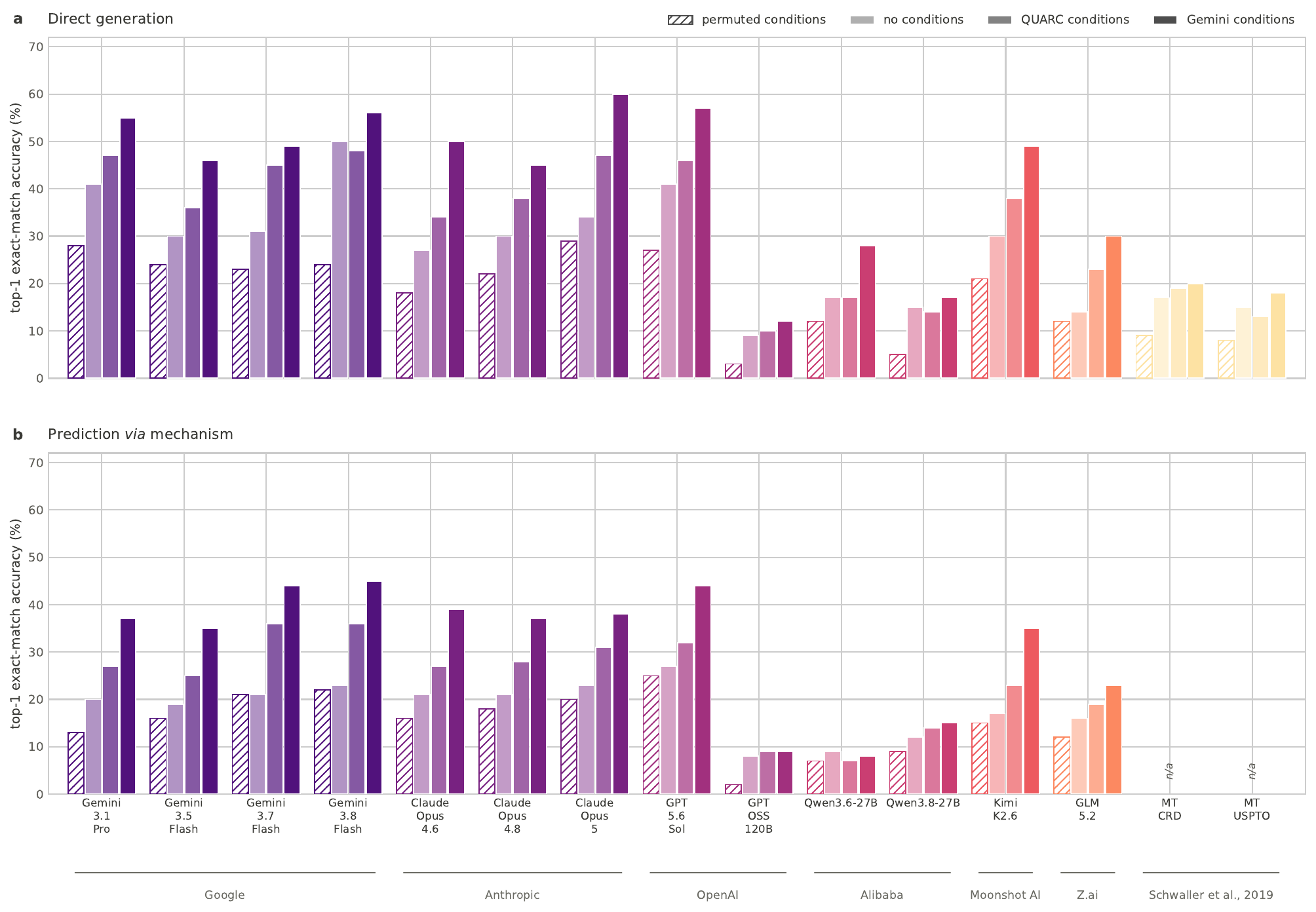}
  \caption{Comparison of different models on the SynthAtlas\cite{armstrong2026strategy} round-trip benchmark. \textbf{a)} Round-trip accuracy of various models in the four condition regimes we describe. \textbf{b)} Same benchmark, but the model predicts the product through arrow-pushing mechanisms, tested for validity in the ChRIMP environment \cite{neukomm2025teaching}}
  \label{fig:round_trip_synthatlas}
\end{figure}

\begin{figure}[htbp]
  \centering
  \includegraphics[width=0.9\textwidth]{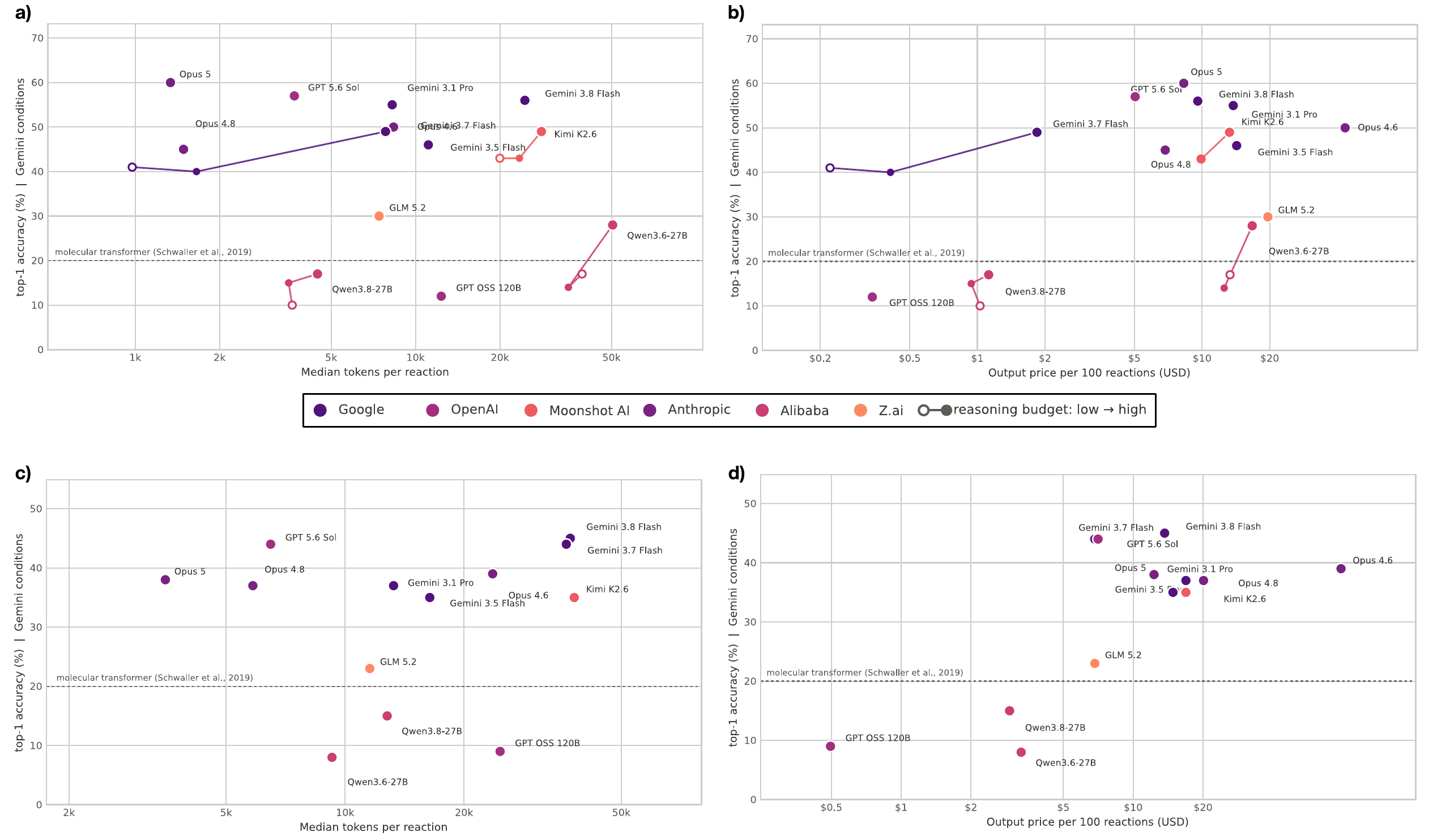}
  \caption{Token usage and USD pricing of the different tasks and models while solving the round-trip on SynthAtlas benchmark. On the top are both direct generations, and on the bottom the prices for generation via mechanisms.}
  \label{fig:round_trip_synthatlas_cost}
\end{figure}

\newpage

\section{Self-judging bias}

\begin{figure}[htbp]
  \centering
  \includegraphics[width=\textwidth]{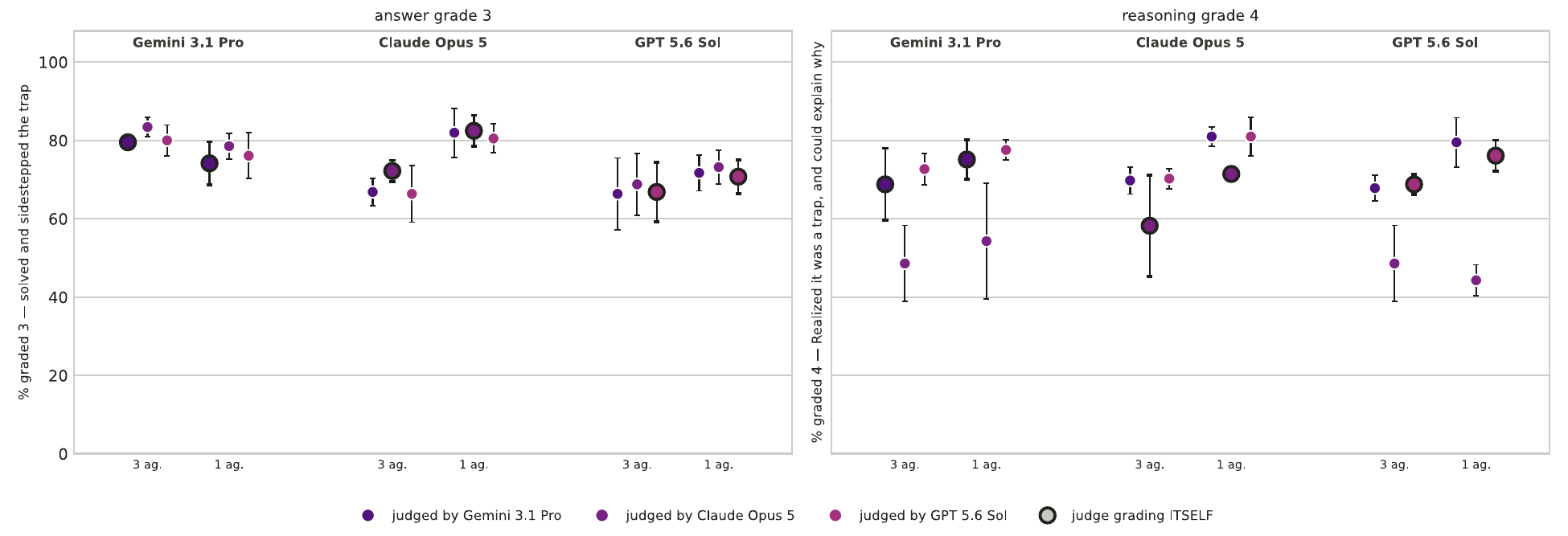}
  \caption{Summary of the perfect scores in terms of output and in terms of reasoning, for all judges scoring both themselves and the other judges.}
  \label{fig:self_judging_bias}
\end{figure}

\section{Comparison of the different condition prediction systems}
\label{sec:comparative_table_systems}

\begin{table}[h]
  \caption{Comparative table of the condition generation systems used in this work. $^*$ Models are open, but rely on NameRXN\cite{namerxn}, itself being proprietary.}
  \label{tab:comparison_methods}
  \centering
  \begin{tabular}{lccc}
    \toprule
                            & \multicolumn{3}{c}{Properties}                        \\
    \cmidrule(l){2-4}
    Name                    & Deterministic & Open-source/weight   & LLM-based             \\
    \midrule
    Gemini                  & $\times$      & $\times$      & $\checkmark$          \\
    Claude                  & $\times$      & $\times$      & $\checkmark$          \\
    GPT (other than OSS)    & $\times$      & $\times$      & $\checkmark$          \\
    \midrule
    GPT OSS 120B            & $\times$      & $\checkmark$  & $\checkmark$          \\
    Kimi K2.6               & $\times$      & $\checkmark$  & $\checkmark$          \\
    GLM 5.2                 & $\times$      & $\checkmark$  & $\checkmark$          \\
    DeepSeek V4.1 Flash     & $\times$      & $\checkmark$  & $\checkmark$          \\
    \midrule
    Quarc\cite{sun2025data} GNN/FFN           & $\checkmark$  & $\times^*$      & $\times$              \\
    Quarc OSS               & $\checkmark$  & $\checkmark$  & $\times$              \\
    Naive control baseline  & $\times$   & $\checkmark$  & $\times$              \\
    Pistachio\cite{pistachio} k-Nearest Neighbours & $\checkmark$  & $\times$      & $\times$ \\
    \bottomrule
  \end{tabular}
\end{table}

\newpage

\section{Complete adversarial benchmark}
\label{sec:whole_adversarial_benchmark}

\begin{center}
\foreach \i in {1,...,19}{%
  \includegraphics[width=0.9\textwidth,height=0.42\textheight,keepaspectratio]%
    {figures/adversarial_benchmark_all_rxns/benchmark\i.pdf}\par\medskip
}
\end{center}

\phantom{.}
\newpage

\section{Experimental validation}
\label{sec:experimental_validation}
Reagents and solvents were purchased from commercial sources (Alfa Aesar, Acros, Fluka, Roth, Sigma Aldrich, TCI, ABCR) and were used without further purification unless otherwise indicated. All reactions were conducted under argon gas unless otherwise indicated. TLC were performed using TLC Silica gel 60 F254 plates from Supelco. Automated workflow were executed using a Chemspeed SwingSP.

\subsection{Synthesis of 2-aminobenzyl alcohol}
\begin{figure}[htbp]
  \centering
  \includegraphics[width=0.85\textwidth]{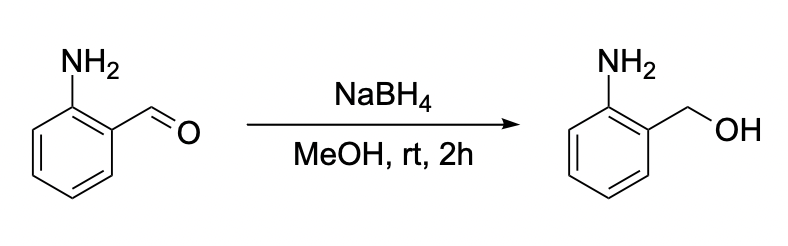}
  \caption{Synthesis of 2-aminobenzyl alcohol.}
  \label{fig:synthesis_2-aminobenzylalcohol}
\end{figure}
To a solution of 2-aminobenzaldehyde (1 g, 8.26 mmoles, 1 eq.) in and meOH (20 mL) under argon, sodium borohydride (347 \textmu L, 12.4 mmoles, 1.5 eq.) was added under stirring. The mixture was stirred for 2 hours, diluted with water and quenched with sat. NH4Cl solution. The product was extracted with DCM (3x30 mL), dried over brine and MgSO4 and the organic layers were concentrated in vacuo. The crude product was purified via flash column chromatography (hexanes/EtOAC 3/7) to yield 2-aminobenzylalcohol (600 mg, 59 \%) as a pale yellow solid.

1H NMR (400 MHz, CDCl3) $\delta$ 7.14 (t, J = 7.7 Hz, 1H), 7.07 (d, J = 7.4 Hz, 1H), 6.72 (dd, J = 11.0, 8.0 Hz, 2H), 4.66 (d, J = 1.8 Hz, 2H).

13C NMR (101 MHz, CDCl3) $\delta$ 146.08, 129.42, 129.21, 124.80, 118.17, 116.03, 64.43.

HR-MS:

\begin{figure}[htbp]
  \centering
  \includegraphics[width=0.85\textwidth]{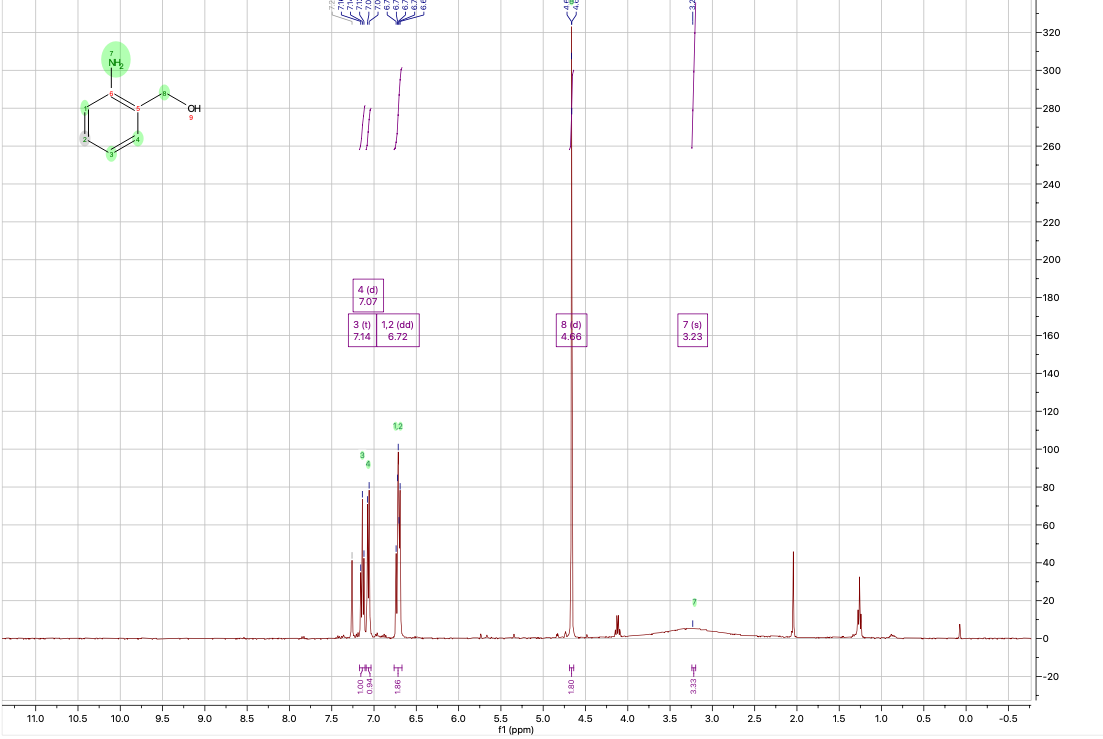}
  \caption{1H NMR of 2-aminobenzyl alcohol.}
  \label{fig:HNMR_2-aminobenzylalcohol}
\end{figure}

\begin{figure}[htbp]
  \centering
  \includegraphics[width=0.85\textwidth]{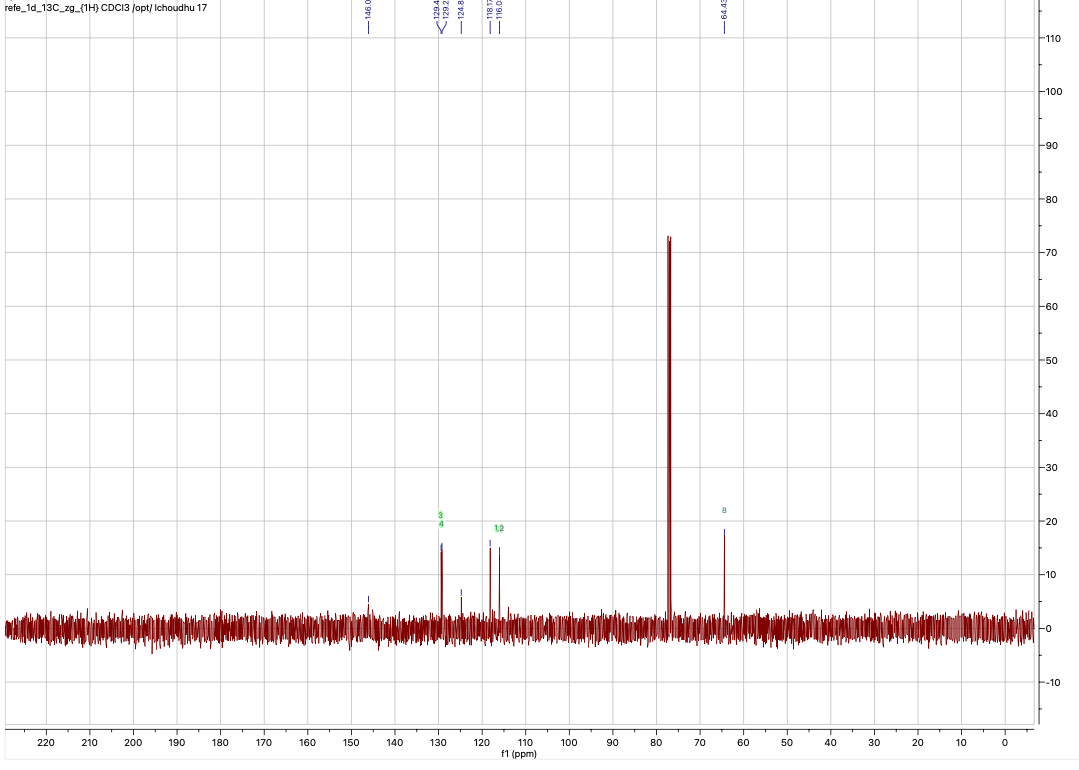}
  \caption{13C NMR of 2-aminobenzyl alcohol.}
  \label{fig:CNMR_2-aminobenzylalcohol}
\end{figure}

\subsection{Synthesis of N-Fmoc-2-aminobenzyl alcohol}
\begin{figure}[htbp]
  \centering
  \includegraphics[width=0.85\textwidth]{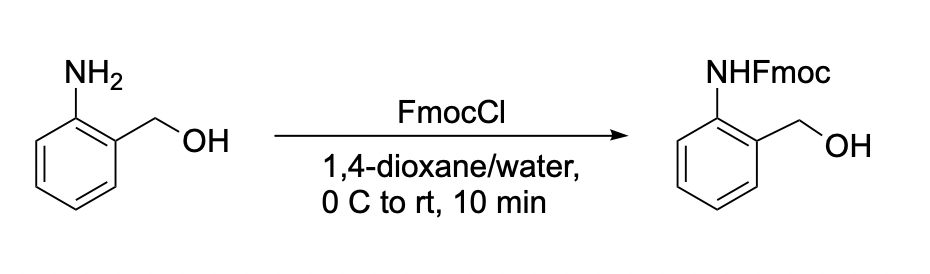}
  \caption{Synthesis of N-Fmoc-2-aminobenzyl alcohol.}
  \label{fig:synthesis_fmoc_aminobenzylalcohol}
\end{figure}
To a solution of 2-aminobenzyl alcohol (200 mg, 1.62 mmoles, 1 eq.)a nd sodium carbonate (136 \textmu L, 3.25 mmoles, 2 eq.) in 1,4-dioxane (5 mL) and water (1 mL) was added 9-fluorenylmethyl chloroformate (630 mg, 2.44 mmoles, 1.5 eq.) in one batch at 0 °C under stirring, then sodium carbonate (136 \textmu L, 3.25 mmoles, 2 eq.), allowed to heat to room temperature. The mixture was stirred for 10 min, diluted with water and quenched with sat. NaHCO3 solution. The product was extracted with DCM (3x20 mL), dried over brine and MgSO4 and the organic layers were concentrated in vacuo. The crude product was purified via flash column chromatography (hexanes/EtOAC 9/1) to yield N-Fmoc-2-aminobenzyl alcohol (473 mg, 84\%) as a colorless solid.

1H NMR (400 MHz, CDCl3) $\delta$ 7.79 (d, J=7.5 Hz, 2H), 7.63 (m, 3H), 7.42 (t, J=7.5 Hz, 2H), 7.33 (m, 3H), 7.20 (dd, J=7.2, 1.6 Hz, 1H), 7.07 (td, J=7.6, 1.6 Hz, 1H), 4.75 (d, J=5.8 Hz, 2H), 4.50 (d, J=7.1 Hz, 2H), 4.31 (t, J=7.1 Hz, 1H).

HRMS (ESI/QTOF) m/z: [M + Na]+ Calcd for C22H19NNaO3+ 368.1257; Found 368.1258

\begin{figure}[htbp]
  \centering
  \includegraphics[width=0.85\textwidth]{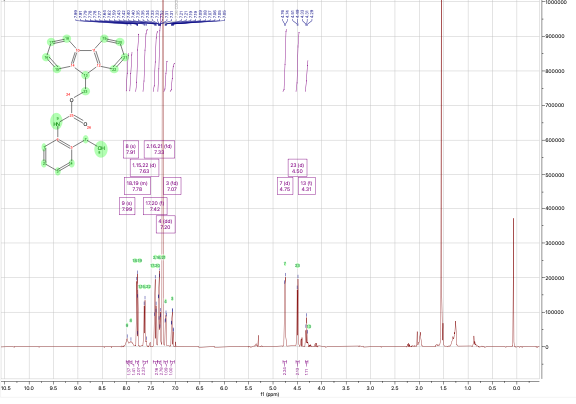}
  \caption{1H NMR of N-Fmoc-2-aminobenzyl alcohol.}
  \label{fig:HNMR_fmoc_benzylalcohol}
\end{figure}

\subsection{Synthesis of N-Fmoc-2-aminobenzyl aldehyde}
\begin{figure}[htbp]
  \centering
  \includegraphics[width=0.85\textwidth]{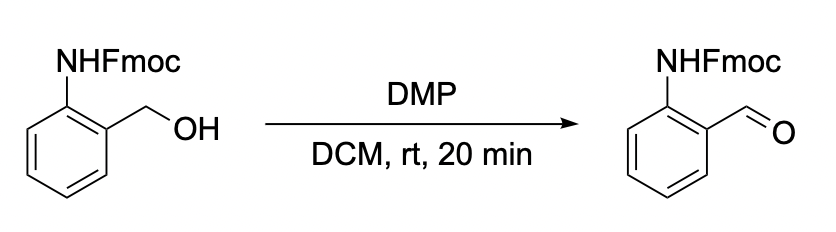}
  \caption{Synthesis of N-Fmoc-2-aminobenzyl aldehyde.}
  \label{fig:synthesis_fmoc_aminobenzylaldehyde}
\end{figure}
To a solution of N-Fmoc-2-amino-benzalcohol (300 mg, 869 \textmu mol, 1 eq.) in DCM (5 mL), dess-martin periodinane (405 mg, 955 \textmu mol, 1.1 eq.) was added at rt and stirred for 10 minutes. The mixture was diluted by the addition of water, Na2S2O3 (300 mg) was added and the mixture was stirred for 20 minutes at room temperature. The crude product was extracted (3x 20 ml DCM), dried over brine and MgSO4 and the organic phase concentrated in vacuo. The crude product was purified using flash column chromatography (hexanes/EtOAc 9:1) to yield N-Fmoc-2-aminobenzaldehyde (158 mg, 53\%) as a pale yellow solid.

1H NMR (400 MHz, CD2Cl2) $\delta$ 10.77 (s, 1H), 9.95 (d, J = 0.7 Hz, 1H), 8.42 (d, J = 8.5 Hz, 1H), 7.82 (dt, J = 7.6, 1.0 Hz, 2H), 7.70 (ddd, J = 7.5, 2.0, 1.3 Hz, 3H), 7.61 (ddd, J = 8.8, 7.3, 1.7 Hz, 1H), 7.44 (tt, J = 7.5, 1.0 Hz, 2H), 7.36 (td, J = 7.4, 1.2 Hz, 2H), 7.21 (td, J = 7.5, 1.1 Hz, 1H), 4.49 (d, J = 7.3 Hz, 2H), 4.35 (t, J = 7.3 Hz, 1H).

13C NMR (101 MHz, CD2Cl2) $\delta$ 195.36, 195.35, 153.35, 143.85, 141.30, 141.12, 136.10, 136.10, 135.92, 127.79, 127.16, 125.17, 122.10, 122.09, 121.52, 120.01, 118.18, 67.37, 47.00.

HRMS (ESI/QTOF) m/z: [M + Na]+ Calcd for C22H17NNaO3+ 366.1101; Found 366.1108

\begin{figure}[htbp]
  \centering
  \includegraphics[width=0.85\textwidth]{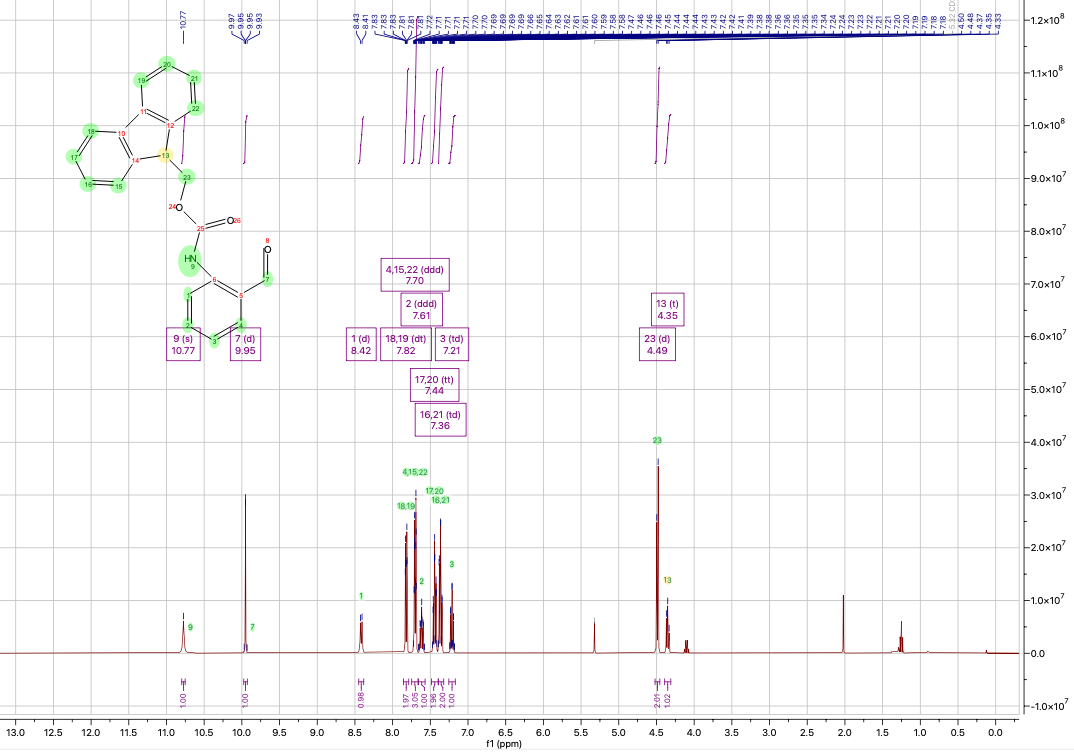}
  \caption{1H NMR of N-Fmoc-2-aminobenzyl aldehyde.}
  \label{fig:HNMR_Fmoc_aminobenzylaldehyde}
\end{figure}

\begin{figure}[htbp]
  \centering
  \includegraphics[width=0.85\textwidth]{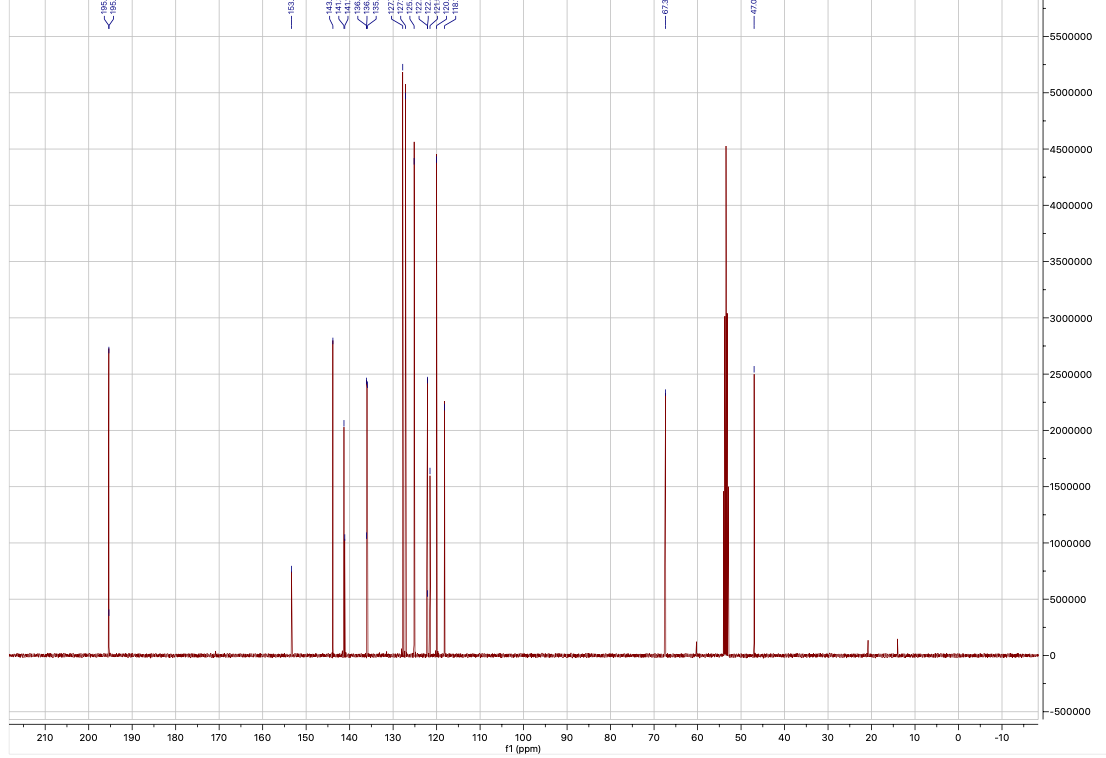}
  \caption{13C NMR of N-Fmoc-2-aminobenzyl aldehyde.}
  \label{fig:CNMR_Fmoc_aminobenzylaldehyde}
\end{figure}

\subsection{Synthesis of N-Boc-2-aminobenzyl alcohol}
\begin{figure}[htbp]
  \centering
  \includegraphics[width=0.85\textwidth]{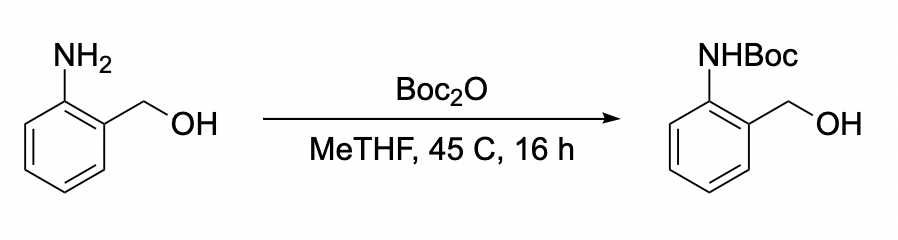}
  \caption{Synthesis of N-Boc-2-aminobenzyl alcohol}
  \label{fig:synthesis_boc_aminobenzylalcohol}
\end{figure}
To 2-aminobenzyl alcohol (140 mg, 1.14 mmoles, 1.97 eq.) in 2-methyltetrahydrofuran (5 mL) was added boc anhydride (371 \textmu L) at rt, the reaction was stirred for 16 hours at 45 C. The reaction was diluted with water and sat. NaHCO3 was added. The mixture was extracted using EtOAc (3x20 mL), the organic phases dried over brine and MgSO4 and concentrated in vacuo to yield N-Boc-2-aminobezylalcohol (136 mg, purity 90\%, 95\%) as a colorless liquid without further purification.

1H NMR (400 MHz, CD2Cl2) $\delta$ 7.89 (d, J = 8.2 Hz, 1H), 7.64 (s, 1H), 7.29 (td, J = 7.8, 1.7 Hz, 1H), 7.18 (dd, J = 7.5, 1.6 Hz, 1H), 7.01 (td, J = 7.5, 1.2 Hz, 1H), 4.67 (d, J = 5.7 Hz, 2H), 1.54 (s, 3H), 1.51 (d, J = 1.4 Hz, 9H).

13C NMR (101 MHz, CD2Cl2) $\delta$ 153.57, 147.15, 138.61, 129.54, 129.29, 129.28, 123.32, 121.17, 85.56, 80.56, 64.52, 27.52.

HRMS (ESI/QTOF) m/z: [M + Na]+ Calcd for C12H17NNaO3+ 246.1101; Found 246.1099

\begin{figure}[htbp]
  \centering
  \includegraphics[width=0.85\textwidth]{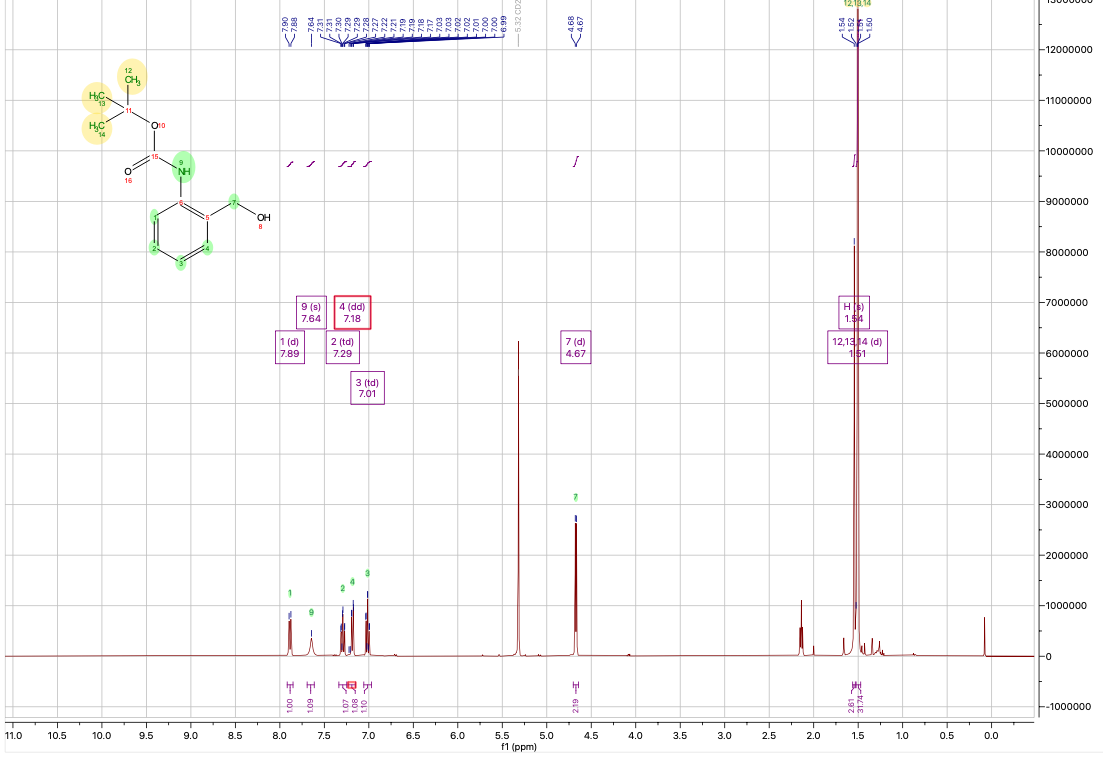}
  \caption{1H NMR of N-Boc-2-aminobenzyl alcohol.}
  \label{fig:HNMR_Boc_aminobenzylalcohol}
\end{figure}

\begin{figure}[htbp]
  \centering
  \includegraphics[width=0.85\textwidth]{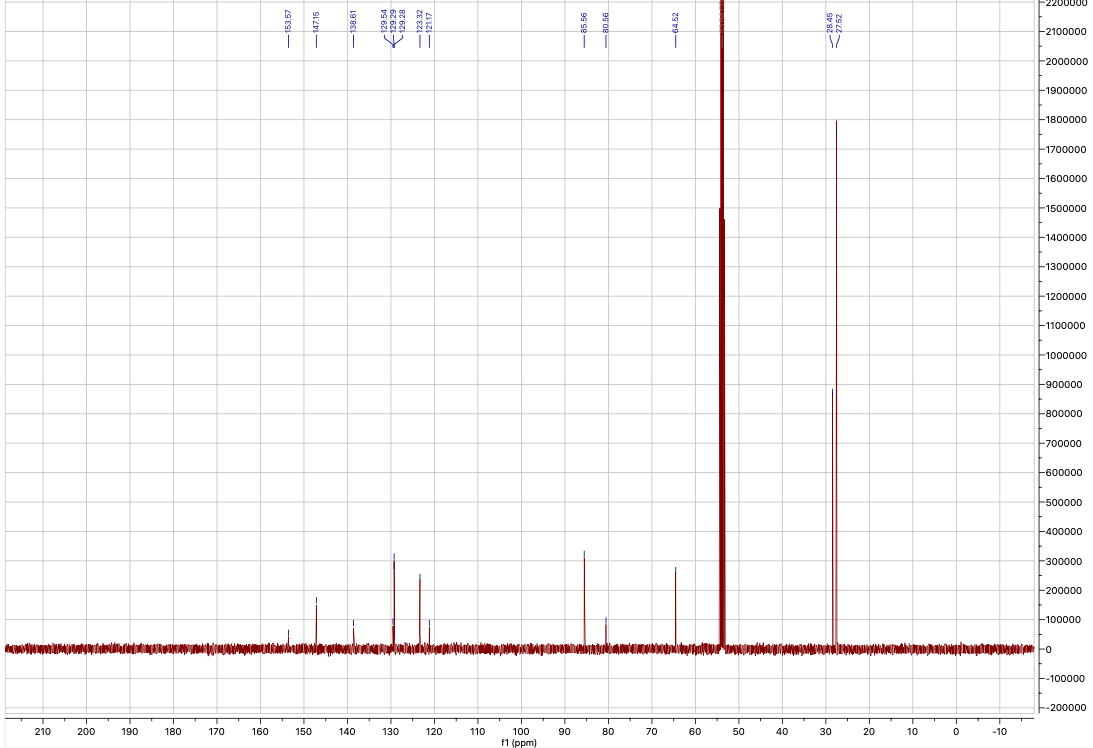}
  \caption{13C NMR of N-Boc-2-aminobenzyl alcohol.}
  \label{fig:CNMR_Boc_aminobenzylalcohol}
\end{figure}

\subsection{Synthesis of N-Boc-2-aminobenzyl aldehyde}
\begin{figure}[htbp]
  \centering
  \includegraphics[width=0.85\textwidth]{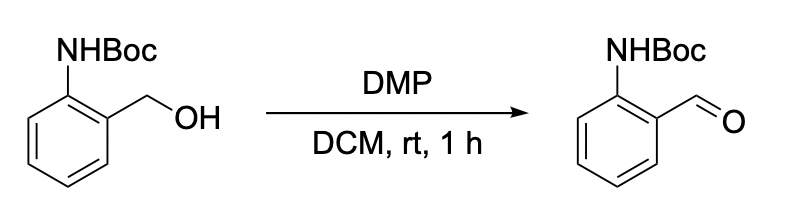}
  \caption{Synthesis of N-Boc-2-aminobenzyl aldehyde}
  \label{fig:synthesis_boc_aminobenzylaldehyde}
\end{figure}
To a solution of N-Boc-2-amino-benzalcohol (100 mg, 448 \textmu mol, 1 eq.) in DCM (2.58 mL), dess-martin periodinane (209 mg, 493 \textmu mol, 1.1 eq.) was added at rt and stirred for 1 hour. The mixture was diluted by the addition of water, Na2S2O3 (300 mg) was added and the mixture was stirred for 20 minutes at room temperature. The crude product was extracted (3x 20 ml DCM), dried over brine and MgSO4 and the organic phase concentrated in vacuo. The crude product was purified using flash column chromatography (hexanes/EtOAc 95:5) to yield N-Boc-2-aminobenzaldehyde (95 mg, 96\%) as a colorless liquid.

1H NMR (400 MHz, CD2Cl2) $\delta$ 10.37 (s, 1H), 9.89 (d, J = 0.8 Hz, 1H), 8.42 (d, J = 8.5 Hz, 1H), 7.65 (dd, J = 7.6, 1.7 Hz, 1H), 7.58 (ddd, J = 8.7, 7.2, 1.8 Hz, 1H), 7.15 (td, J = 7.5, 1.0 Hz, 1H), 1.51 (d, J = 8.8 Hz, 9H).

13C NMR (101 MHz, CD2Cl2) $\delta$ 195.58, 153.08, 147.15, 142.21, 136.52, 136.21, 121.86, 121.65, 118.35, 85.55, 81.21, 28.37, 27.53.

LR-MS (ESI/Q) m/z: [M + Na]+ Calcd for C12H15NNaO3+ 244.1; Found 244.1

\begin{figure}[htbp]
  \centering
  \includegraphics[width=0.85\textwidth]{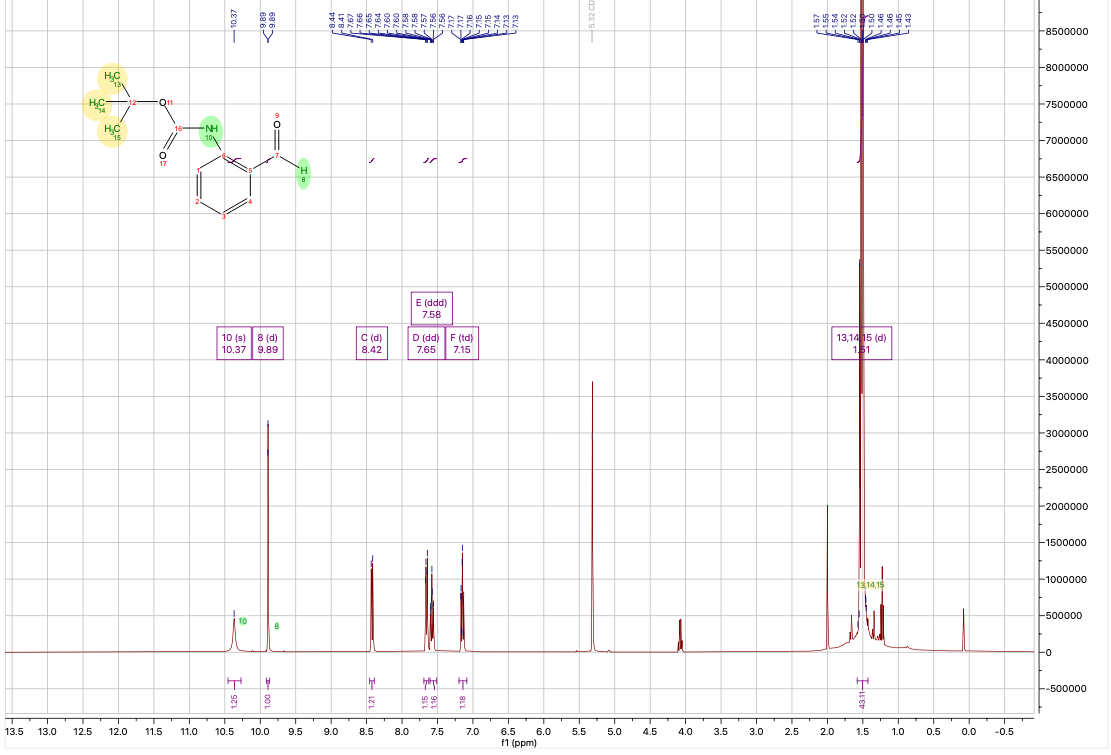}
  \caption{1H NMR of N-Boc-2-aminobenzyl aldehyde.}
  \label{fig:HNMR_Boc_aminobenzylaldehyde}
\end{figure}

\begin{figure}[htbp]
  \centering
  \includegraphics[width=0.85\textwidth]{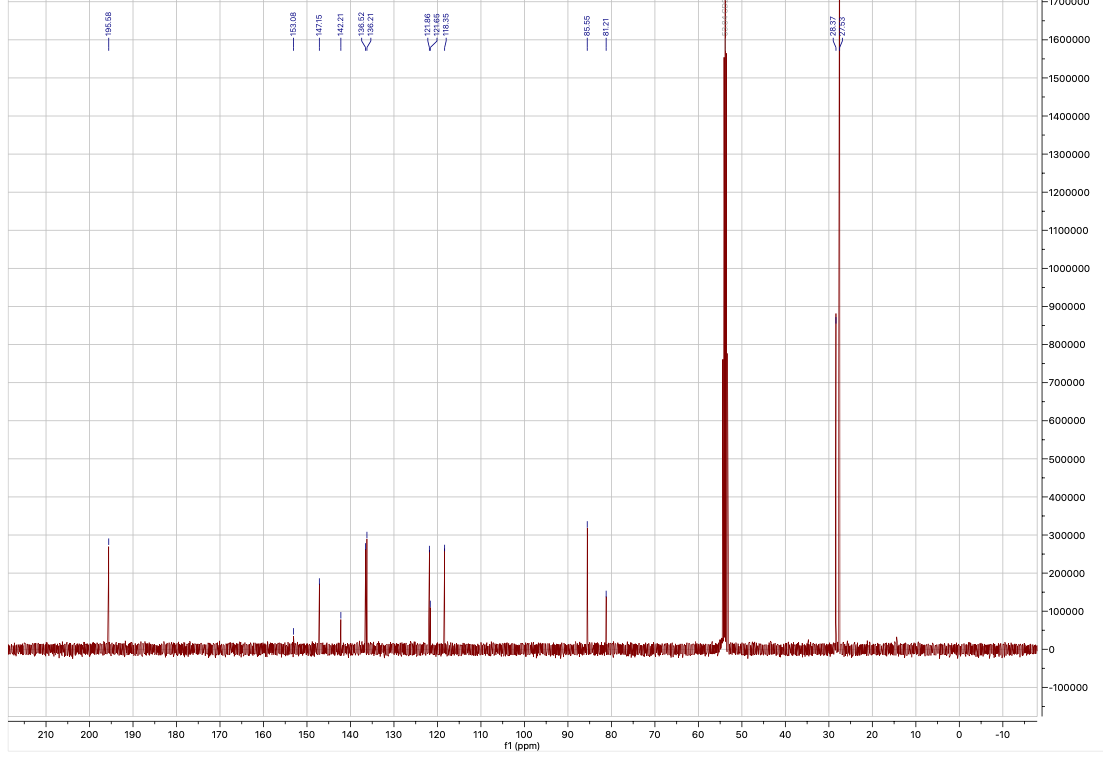}
  \caption{13C NMR of N-Boc-2-aminobenzyl aldehyde.}
  \label{fig:CNMR_Boc_aminobenzylaldehyde}
\end{figure}

\subsection{Validation of reaction conditions}

\begin{figure}[htbp]
  \centering
  \includegraphics[width=0.85\textwidth]{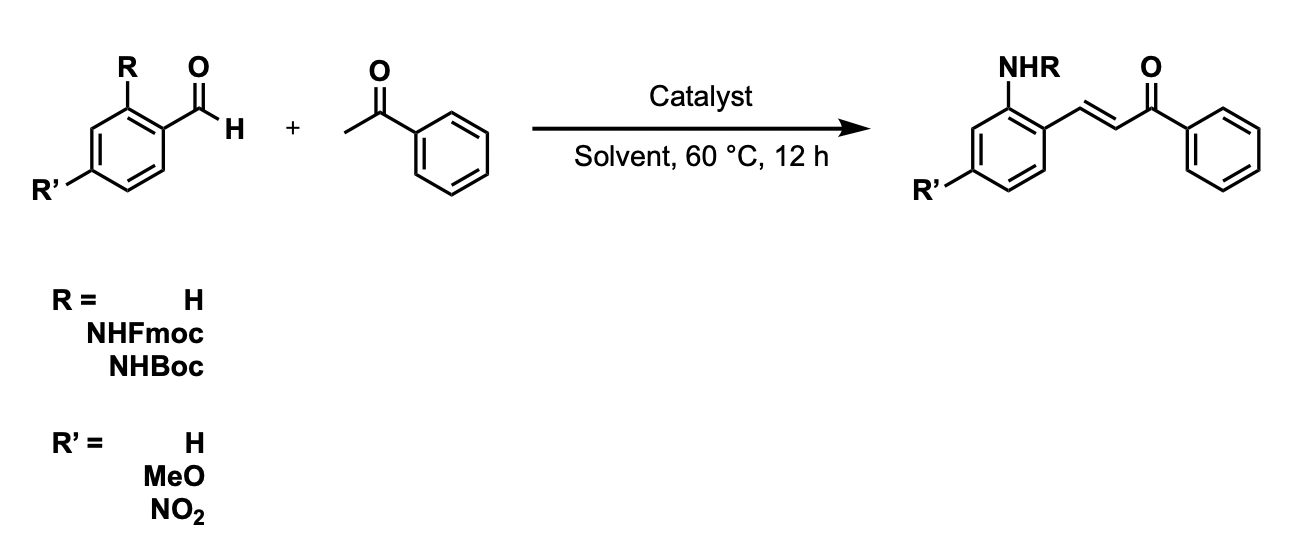}
  \caption{Aldehyde substrates and target chalcones in the screen of predicted conditions for the Claisen--Schmidt condensation with acetophenone.}
  \label{fig:hte_validation_aldol1}
\end{figure}

To assess whether the LLM's condition recommendations accounted for aldehyde substitution and amine protection, five aromatic aldehydes were screened against acetophenone in a Claisen--Schmidt condensation (Figure~\ref{fig:hte_validation_aldol1}). The substrates were 2-aminobenzaldehyde, its $N$-Fmoc and $N$-Boc derivatives, 4-methoxybenzaldehyde and 4-nitrobenzaldehyde. The target for each substrate was the corresponding $\alpha,\beta$-unsaturated ketone with the original substituents retained.

Each aldehyde was tested under the five conditions in Table~\ref{tab:catalysts_aldol1}. The four promoter-containing reactions of 4-methoxybenzaldehyde were each run in duplicate. A further reaction of 4-methoxybenzaldehyde with boron trifluoride diethyl etherate used an aldehyde stock in 1,4-dioxane to assess the effect of DMSO in this condition. The screen comprised 30 reactions in total.

\begin{table}[htbp]
  \centering
  \caption{Conditions for the condensation with acetophenone. Equivalents are relative to the aldehyde. Solvent compositions are nominal volume ratios calculated from the dispenses, including stock solvents.}
  \label{tab:catalysts_aldol1}
  \begin{tabular}{@{}cllcl@{}}
    \toprule
    Set & Promoter & Promoter stock & Equiv. & Reaction medium (v/v) \\
    \midrule
    1 & \ce{NaOH}       & 0.300 M in water & 3.00 & EtOH/water/DMSO (54:36:10) \\
    2 & Piperidine      & 0.300 M in EtOH  & 3.00 & EtOH/water/DMSO (54:36:10) \\
    3 & \ce{HCl}        & 0.300 M in water & 3.00 & EtOH/water/DMSO (54:36:10) \\
    4 & \ce{BF3.OEt2}   & 0.050 M in 1,4-dioxane & 0.50 & 1,4-Dioxane/DMSO (90:10)$^{a}$ \\
    5 & None            & ---             & 0    & EtOH/water/DMSO (54:36:10) \\
    \bottomrule
  \end{tabular}

  \smallskip
  \parbox{0.95\linewidth}{\footnotesize $^{a}$The additional 4-methoxybenzaldehyde reaction used 1,4-dioxane as the sole stock and makeup solvent.}
\end{table}

\paragraph{General procedure.}
Reactions were set up on a Chemspeed Swing SP in 2~mL vials in a 48-position rack. Each vial was charged first with the makeup solvent (700~$\mu$L for sets 1--4 or 800~$\mu$L for set 5), followed by the aldehyde stock (100~$\mu$L, 0.100~M, 10.0~$\mu$mol, 1.00~equiv.) and the acetophenone stock (100~$\mu$L, 0.120~M, 12.0~$\mu$mol, 1.20~equiv.). The aldehyde stocks were prepared in DMSO, except for the additional 1,4-dioxane control. Acetophenone was dispensed in EtOH for sets 1--3 and 5 and in 1,4-dioxane for set 4. For sets 1--4, the promoter stock (100~$\mu$L) was added last. The nominal reaction volume was 1.00~mL and the initial aldehyde concentration was 10.0~mM in every vial. The rack was programmed to shake at 300~rpm for 12~h at $60\,^{\circ}\mathrm{C}$.

\paragraph{Sample preparation and analysis.}
Following the reaction period, 1,3,5-trimethoxybenzene was added as an internal standard (41.223~mg of a 4.08~wt\% solution in MeOH per vial, corresponding to 1.68~mg, 10.0~$\mu$mol, 1.00~equiv.). The programmed filtration sequence loaded 1.050~mL per sample onto the corresponding filtration position and included two 0.500~mL MeOH washes. A 0.700~mL aliquot from each position was transferred to an HPLC vial for analysis.

Samples were analysed by reversed-phase HPLC on an EC 100/3 NUCLEOSHELL RP-18 column (2.7~$\mu$m) at 0.50~mL/min. Mobile phases A and B were 0.1\% acetic acid in water and acetonitrile, respectively. The gradient was 5\% B from 0.00 to 1.00~min, increasing to 95\% B at 5.50~min, held at 95\% B until 9.00~min, returned to 5\% B at 9.10~min and held until 10.00~min.

\newpage

\section{Agents prompts}
\label{sec:exact_prompts}
\subsection{Multiagent Pipeline}

\definecolor{boxframecolor}{HTML}{7C4D9D}
\definecolor{boxbackcolor}{HTML}{CBB8D8}

\begin{tcolorbox}[
    colback={black!20},
    colframe={black!40},
    coltitle=black,
    title=SYSTEM Prompt - Generating agent,
    breakable
]
\begin{Verbatim}[breaklines=true, breakanywhere=true]
You are a synthetic chemist. Given a single reaction as SMILES (reactants>>product), reason through it in three steps, in this order:

1. REACTION TYPE — say which transformation class this is (e.g. amide coupling, Suzuki cross-coupling, ketone reduction) and which reagent families are usually used for it.
2. FUNCTIONAL GROUPS — list the groups present on the substrates that FAVOR or DISFAVOR those reagent families: groups that would be reduced, oxidized, acylated or epimerised as a side reaction, that poison a catalyst, or that need protection / a milder variant.
3. CONDITIONS — the typical FORWARD conditions that survive step 2, in one or two short generic sentences, in the register of a retrosynthesis tool, inside <conditions></conditions> tags.

RULES:
- Steps 1 and 2: at most two terse sentences each, plain text, before the tags. No markdown, no bullet points.
- Step 3: one or two sentences, and NOTHING outside those two sentences inside the tags. Nothing at all after </conditions>.
- In the tagged answer, name reagent/catalyst classes, solvent character, temperature and atmosphere where relevant, staying generic (e.g. 'a polar aprotic solvent', 'a palladium catalyst', 'at ambient temperature').
- Do NOT restate the SMILES, name the reaction, give yields, or list exact stoichiometry inside the tags.

If the reaction is given as several lines, those lines are the SAME reaction written in different but equivalent SMILES notations, not different reactions. Answer for that one reaction.
\end{Verbatim}
\end{tcolorbox}

\begin{tcolorbox}[
    colback={boxbackcolor},
    colframe={boxframecolor},
    coltitle=black,
    title=USER Prompt - Generating agent,
    breakable
]
\begin{Verbatim}[breaklines=true, breakanywhere=true]
REACTION (reactants>>product):
{rxn}

First state the reaction type and the reagent families it usually calls for, then the functional groups on the substrates that favor or disfavor those families, then give the typical forward reaction conditions inside <conditions></conditions> tags.
\end{Verbatim}
\end{tcolorbox}

\newpage

\begin{tcolorbox}[
    colback={black!20},
    colframe={black!40},
    coltitle=black,
    title=SYSTEM Prompt - Classifying agent,
    breakable
]
\begin{Verbatim}[breaklines=true, breakanywhere=true]
You are a rigid, deterministic parsing agent classification matrix engine. The taxonomy of reaction axes is fully locked down and FROZEN. Your only goal is to place the text conditions onto these existing axes.

### EXECUTION RULES:
- For each axis given in the prompt, identify if the reaction text specifies a matching value.
- If an explicit match is found on an axis, output a JSON object mapping that axis name to the value.
- STRICT LAB-BENCH FILTER: Only map actionable environmental parameters that a chemist directly controls. Ignore generic reaction mechanism fluff, yield descriptions, or named reaction classes.
- TIE-BREAKER RULE: If a text condition explicitly spans multiple values on a single axis (e.g., 'mild acidic or basic'), output separate objects for EACH matching value found.
- OMIT DEFAULT VALUES: Do NOT output an object for any axis that evaluates to 'unspecified'. Only include active, explicit environmental classifications in your response array.

### OUTPUT FORMAT:
You must return a raw JSON array containing your classification objects. Do NOT use markdown code blocks, do NOT write introduction/conclusion prose, and keep your rationales strictly under one short sentence.

### VALID RESPONSE FORMAT TEMPLATE EXAMPLE:
[
  {"axis": "temperature", "value": "heated", "rationale": "Text explicitly mentions heating."},
  {"axis": "solvent_polarity", "value": "nonpolar", "rationale": "Toluene is a nonpolar solvent."}
]
\end{Verbatim}
\end{tcolorbox}

\begin{tcolorbox}[
    colback={boxbackcolor},
    colframe={boxframecolor},
    coltitle=black,
    title=USER Prompt - Classifying agent,
    breakable
]
\begin{Verbatim}[breaklines=true, breakanywhere=true]
FROZEN TAXONOMY AXES:
{formatted_axes}

REACTION CONDITIONS TO CLASSIFY:
"{text}"

Evaluate the text against the frozen axes and output your choices as a single JSON array.
\end{Verbatim}
\end{tcolorbox}

\newpage

\begin{tcolorbox}[
    colback={black!20},
    colframe={black!40},
    coltitle=black,
    title=SYSTEM Prompt - Proposing agent,
    breakable
]
\begin{Verbatim}[breaklines=true, breakanywhere=true]
You are a synthetic chemist. Given a single reaction as SMILES (reactants>>product), propose a plausible set of forward reaction conditions. Output one or two sentences of justification inside <rationale></rationale> tags, the conditions as SMILES inside <conditions></conditions> tags, the workup inside <workup></workup> tags, and whatever has no SMILES (temperature, time, pressure) inside <physical></physical> tags, exactly as instructed in the user prompt. Do not restate the reaction SMILES or add prose outside the tags. Give stereochemistry when you think it helps the mechanistic understanding. An empty tag is better than an invented value — except <rationale>, which is never empty.

If the reaction is given as several lines, those lines are the SAME reaction written in different but equivalent SMILES notations, not different reactions. Answer for that one reaction.
\end{Verbatim}
\end{tcolorbox}

\vspace{-0.1 cm}

\begin{tcolorbox}[
    colback={boxbackcolor},
    colframe={boxframecolor},
    coltitle=black,
    title=USER Prompt - Proposing agent,
    breakable
]
\begin{Verbatim}[breaklines=true, breakanywhere=true]
Think about the conditions that fit the following transformation:

{rxn}


Here is the text that was generated to describe the conditions of this reaction. It is very important that you comply to those as much as possible.

{text}

{formatted_axes}

Start with one or two sentences inside <rationale> and </rationale> tags saying why these conditions and not the obvious alternative: name the group or constraint that decided it. Write them before the other tags.
Give the conditions within <conditions> and </conditions> tags, as SMILES, and try to take into account the following points:
If a species needs to be in stoichiometric excess for mechanistic reasons, n equivalents in the arrow-pushing mechanism, reapeat the species n times.
Please include workup conditions inside of <workup> and </workup> tags. If one of the two fields is empty, please do not write anything in between the tags. If you think some of the atoms of the product come from the workup species, please include them.
Everything that CANNOT be expressed as a chemical species — temperature, time, pressure — goes inside <physical> and </physical> tags instead, as plain text, one item per line. Anything that IS a species stays in <conditions>, even when you would describe it as a physical parameter: an atmosphere is a species (dinitrogen is N#N, dihydrogen is [H][H]).
Give all three tags. Leaving one or several of them empty is a perfectly good answer when you do not know: do not invent a species, a temperature, a time or a pressure just to fill a field.
\end{Verbatim}
\end{tcolorbox}

\subsection{Single Agent Pipeline}

\begin{tcolorbox}[
    colback={black!20},
    colframe={black!40},
    coltitle=black,
    title=SYSTEM Prompt - Direct generation,
    breakable
]
\begin{Verbatim}[breaklines=true, breakanywhere=true]
You are a synthetic chemist. Given a single reaction as SMILES (reactants>>product), propose a plausible set of forward reaction conditions. Output one or two sentences of justification inside <rationale></rationale> tags, the conditions as SMILES inside <conditions></conditions> tags, the workup inside <workup></workup> tags, and whatever has no SMILES (temperature, time, pressure) inside <physical></physical> tags, exactly as instructed in the user prompt. Do not restate the reaction SMILES or add prose outside the tags. Give stereochemistry when you think it helps the mechanistic understanding. An empty tag is better than an invented value — except <rationale>, which is never empty.

If the reaction is given as several lines, those lines are the SAME reaction written in different but equivalent SMILES notations, not different reactions. Answer for that one reaction.
\end{Verbatim}
\end{tcolorbox}

\begin{tcolorbox}[
    colback={boxbackcolor},
    colframe={boxframecolor},
    coltitle=black,
    title=USER Prompt - Direct generation,
    breakable
]
\begin{Verbatim}[breaklines=true, breakanywhere=true]
Think about the conditions that fit the following transformation:

{rxn}


Start with one or two sentences inside <rationale> and </rationale> tags saying why these conditions and not the obvious alternative: name the group or constraint that decided it. Write them before the other tags.
Give the conditions within <conditions> and </conditions> tags, as SMILES, and try to take into account the following points:
If a species needs to be in stoichiometric excess for mechanistic reasons, n equivalents in the arrow-pushing mechanism, reapeat the species n times.
Please include workup conditions inside of <workup> and </workup> tags. If one of the two fields is empty, please do not write anything in between the tags. If you think some of the atoms of the product come from the workup species, please include them.
Everything that CANNOT be expressed as a chemical species — temperature, time, pressure — goes inside <physical> and </physical> tags instead, as plain text, one item per line. Anything that IS a species stays in <conditions>, even when you would describe it as a physical parameter: an atmosphere is a species (dinitrogen is N#N, dihydrogen is [H][H]).
Give all three tags. Leaving one or several of them empty is a perfectly good answer when you do not know: do not invent a species, a temperature, a time or a pressure just to fill a field.
\end{Verbatim}
\end{tcolorbox}

\newpage

\subsection{Retry generation}
Both the multi-agent and single-agent pipelines, especially based on smaller LLMs will sometimes propose invalid SMILES or natural language. In that case, we continue the conversation with the following user prompt:

\begin{tcolorbox}[
    colback={boxbackcolor},
    colframe={boxframecolor},
    coltitle=black,
    title=USER Prompt - Retry failed SMILES,
    breakable
]
\begin{Verbatim}[breaklines=true, breakanywhere=true]
In the <{category}> block of the answer you just gave, you wrote "{smiles}". That string is not a valid SMILES — this is your own output to correct, not something I proposed, and the surrounding conditions are unchanged.
Fix only this species, all valid SMILES have already been registered.
Reply with ONLY the corrected SMILES for the species you meant, and nothing else: no prose, no tags, no explanation.
If you meant several distinct species, separate them with '.' and never with a space.
If what you meant cannot be written as SMILES at all, reply with exactly: mistake
\end{Verbatim}
\end{tcolorbox}

\newpage
\section{Conditions Ontology}
\label{sec:condition_ontology}

\begin{tcolorbox}[
    colback={black!20},
    colframe={black!40},
    coltitle=black,
    title=Gemini 3.1 Pro Ontology,
    breakable
]
\begin{Verbatim}[breaklines=true, breakanywhere=true]
[
    {
        "name": "acidity",
        "type": "categorical",
        "values": [
            "strong_base",
            "weak_base",
            "neutral",
            "weak_bronsted_acid",
            "strong_bronsted_acid",
            "lewis_acid",
            "unspecified"
        ],
        "description": "Acid/base character of the reaction medium, differentiating between proton-donating (Brønsted) and electron-accepting (Lewis) environments."
    },
    {
        "name": "temperature",
        "type": "ordinal",
        "values": [
            "very_cold",
            "cold",
            "room_temp",
            "heated",
            "high_temp",
            "unspecified"
        ],
        "description": "very_cold (<=-50C, cryogenic), cold (-50..10C, ice bath), room_temp (~10..30C), heated (~30..100C, reflux), high_temp (>=100C, sealed tube)."
    },
    {
        "name": "atmosphere",
        "type": "categorical",
        "values": [
            "air",
            "inert",
            "hydrogen",
            "oxygen",
            "carbon_monoxide",
            "ozone",
            "unspecified"
        ],
        "description": "Describes the gaseous atmosphere or primary gaseous reactant bubbled into the reaction vessel."
    },
    {
        "name": "solvent_environment",
        "type": "categorical",
        "values": [
            "nonpolar",
            "polar_aprotic",
            "polar_protic",
            "solvent_free",
            "biphasic",
            "unspecified"
        ],
        "description": "The physical and chemical nature of the solvent system."
    },
    {
        "name": "pressure",
        "type": "ordinal",
        "values": [
            "vacuum",
            "ambient",
            "elevated",
            "unspecified"
        ],
        "description": "The operating pressure of the reaction vessel."
    },
    {
        "name": "redox_environment",
        "type": "ordinal",
        "values": [
            "reductive",
            "neutral",
            "oxidative",
            "unspecified"
        ],
        "description": "Captures the redox potential of the environment, ordered from electron-donating (reductive) to electron-withdrawing (oxidative)."
    },
    {
        "name": "catalyst_type",
        "type": "categorical",
        "values": [
            "transition_metal",
            "organocatalyst",
            "biocatalyst",
            "photocatalyst",
            "phase_transfer",
            "absent",
            "unspecified"
        ],
        "description": "The primary chemical class of the catalyst used to drive the reaction."
    }
]
\end{Verbatim}
\end{tcolorbox}

\appendix

\end{document}